\documentclass{article}
\usepackage[T1]{fontenc}
\usepackage{iclr2027_conference,times}
\iclrfinalcopy
\usepackage{amsmath,amssymb,bm,booktabs,multirow,array}
\usepackage{graphicx,xcolor,microtype}
\usepackage{algorithm,algpseudocode}
\usepackage{float,placeins}
\usepackage{wrapfig}
\usepackage{needspace}
\usepackage[breakable,skins]{tcolorbox}
\usepackage{tikz,pgfplots,pgfplotstable}
\usetikzlibrary{arrows.meta,positioning,calc,fit,backgrounds}
\usepgfplotslibrary{groupplots}
\pgfplotsset{compat=1.18}
\usepackage{hyperref}
\usepackage{url}
\hypersetup{colorlinks=true,citecolor=blue!45!black,linkcolor=blue!45!black,urlcolor=blue!45!black}

\title{AttuneKV: Receiver-Aware KV-Cache Handoff for Efficient Multi-Agent Inference}
\author{\small Hung-Chun Lin$^{1}$, Ching-Lun Tai$^{2}$, Cheng-Yeh Chen$^{1}$, Yuan-Hsiang Lu$^{1}$, Raghupathy Sivakumar$^{1}$\\
{\normalfont $^{1}$Georgia Institute of Technology\quad $^{2}$Independent Researcher}}

\newcommand{\TTFTDenseLongMs}{484.3}
\newcommand{\TTFTAttuneKVLongMs}{165.9}
\newcommand{\TTFTAttuneKVProfileMs}{164.8}
\newcommand{\TTFTRecomputeOnlyProfileMs}{135.2}
\newcommand{\TTFTCacheBlendLongMs}{186.3}
\newcommand{\TTFTKVCOMMLongMs}{439.8}
\newcommand{\TTFTRelayCachingLongMs}{240.6}
\newcommand{\TTFTSpeedupDense}{2.92}

\definecolor{promptblue}{HTML}{286B91}
\newtcolorbox{agentprompt}[2][]{enhanced,
  colback=black!1,colframe=promptblue!45,colbacktitle=promptblue!8,
  coltitle=black,boxrule=0.45pt,arc=1.5pt,
  left=7pt,right=7pt,top=5pt,bottom=5pt,
  fonttitle=\small\bfseries,fontupper=\small,
  before skip=5pt,after skip=5pt,
  title={#2},title after break={#2 (continued)},#1}

\begin{document}
\raggedbottom
\maketitle
\begin{abstract}
Multi-agent large language model (LLM) systems frequently process messages generated by other agents. When agents share a model, the sender's key--value (KV) cache can be transferred to avoid redundant prefilling, but the imported cache is context-dependent and may not match the receiver's context. Moreover, the receiver may need only part of the message during decoding. KV handoff therefore poses two receiver-side resource decisions: where to spend recomputation and which transferred entries to keep in memory. We present AttuneKV, the first KV handoff method to study how to efficiently bring both receiver time to first token (TTFT) and memory below dense prefill. AttuneKV forwards only the first receiver-side token after the message, before any recomputation. Its layerwise attention ranks message positions for recomputation, while the attention-output change induced by removing each entry ranks positions for retention. The same observation supports both decisions without forwarding the incoming message positions for selection or maintaining a persistent KV reference pool. At 12,288 incoming tokens, AttuneKV achieves a 2.92$\times$ TTFT speedup over dense prefill, 1.45$\times$ over RelayCaching, and 1.12$\times$ over CacheBlend. It also reduces KV-handoff memory by 2.0$\times$ relative to dense prefill, CacheBlend, and RelayCaching (0.75 vs. 1.50 GiB of message KV), and it avoids the persistent anchor pool of KVCOMM, which occupies about 24 GiB. On a long-message workload of about 10K input tokens, it reaches 76.95\% accuracy against 77.10\% for dense prefill, and across math problem solving, broad-domain knowledge evaluation, and code generation, the largest drop relative to dense prefill is 3.56 pp.
\end{abstract}

\section{Introduction}
\label{sec:introduction}

Multi-agent large language model (LLM) systems solve complex tasks by allowing specialized agents to exchange natural-language messages and build on one another's outputs \citep{wu2023autogen,hong2023metagpt,qian2023chatdev}. This communication also creates substantial repeated computation. An upstream agent's response is often inserted into the prompt of one or more downstream agents, and every receiver must process the incoming message before generating its own response. During prefill, the LLM computes the key and value representations used by self-attention and stores them in the key--value (KV) cache for subsequent decoding \citep{kwon2023pagedattention}. When the sender and receiver share the same model, however, the KV states of the transferred message already exist from the sender's generation. Transferring these states therefore creates a natural opportunity to avoid repeatedly prefilling the same message at every receiver.

The challenge is that KV states are context-dependent. The representation of a token depends on the context preceding it, while different agents typically have different role instructions, conversation histories, and previously received messages. The sender's KV cache therefore differs from the cache that the receiver would obtain by prefilling the same message under its own context. Directly importing the sender's KV can consequently change the receiver's predictions. Recent systems address this mismatch through selective recomputation or context-dependent KV correction \citep{yao2025cacheblend,ye2025kvcomm,geng2026relaycaching}.

One source of overhead is finding which tokens need recomputation. Selective recomputation can update only a small fraction of the incoming message, but obtaining that fraction may itself require processing many message positions. CacheBlend begins by recomputing all message tokens in an early layer and progressively narrows the recomputing token set in later layers \citep{yao2025cacheblend}. RelayCaching skips shallow layers and confines rectification to a critical middle-layer range, recomputing all message positions up to a detection layer before selecting positions for sparse correction \citep{geng2026relaycaching}. As messages become longer, a receiver may therefore recompute only a small subset of tokens while still spending substantial time identifying that subset. Efficient selective recomputation depends not only on how many tokens are recomputed, but also on how cheaply those tokens can be identified.

A second source of overhead is memory. KV reuse already consumes GPU memory because transferred message KV is kept for subsequent decoding. KVCOMM reduces receiver-side recomputation by maintaining a persistent KV reference pool that estimates context-dependent KV corrections, allowing transferred KV to be corrected without full contextual prefill \citep{ye2025kvcomm}. This reduces recomputation, but adds memory overhead. In a fully connected system with $N$ agents, there are $N(N-1)$ sender-receiver pairs, and maintaining KV pools across these pairs can make pool memory scale as $O(N^2)$. Together, transferred message KV and the KV pool leave less GPU memory for concurrent agents and longer contexts. Efficient KV handoff should therefore reduce both receiver-side computation and memory use.

These two overheads lead to two design questions for receiver-side KV reuse: which transferred KV positions are worth recomputing, and which transferred KV entries are worth retaining. Handoff methods answer the first and retain every message entry \citep{yao2025cacheblend,ye2025kvcomm,geng2026relaycaching}, while eviction methods answer the second within a single context \citep{li2024snapkv,goel2025caote}. We observe that at handoff both are answered by where the receiver's later attention will fall.

We present \textbf{AttuneKV}, a receiver-aware KV-cache handoff method that observes this quantity with a single receiver-side token forward, before any recomputation takes place. After the transferred KV is placed in the receiver's context, AttuneKV forwards one receiver-owned suffix token already present in the formatted prompt. This token produces one query at every layer that attends over the preceding cache. Consequently, even when the incoming messages contain thousands of tokens, the receiver obtains its selection signals by forwarding one query row per layer rather than forwarding the message positions themselves.

AttuneKV uses this receiver-side information in two ways. Receiver attention prioritizes message positions for recomputation, while the attention-output change associated with removing an entry guides retention. The two decisions therefore use signals obtained from the same token forward, which makes retention cheap for AttuneKV, whereas recomputation methods such as CacheBlend and RelayCaching need a further probe after recomputation to save the same memory and spend about twice as much time on it (Section~\ref{sec:ttft}).

\begin{figure}[t]\centering\includegraphics[width=\textwidth]{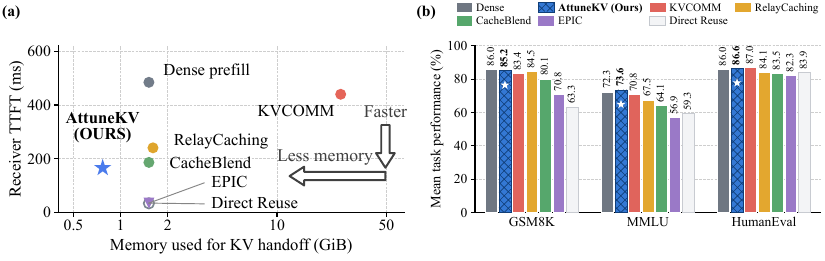}\caption{\textbf{AttuneKV reduces receiver latency and KV-cache memory while preserving task quality.} (a) Receiver time to first token (TTFT) versus memory used for KV handoff at 12,288 incoming tokens. Lower is better on both axes. (b) Mean task performance on GSM8K, MMLU, and HumanEval across the evaluated communication workflows. Higher is better.}\label{fig:headline-results}\end{figure}

Figure~\ref{fig:headline-results} previews the resulting system trade-off. AttuneKV reduces receiver latency and KV-cache memory while maintaining task quality close to dense prefill across the evaluated workloads.

At the longest evaluated efficiency input of 12,288 incoming tokens, AttuneKV achieves a $2.92\times$ receiver-TTFT speedup over dense prefill, $1.45\times$ over RelayCaching, and $1.12\times$ over CacheBlend, while retaining approximately half of the transferred message KV. AttuneKV is the first KV handoff method to study how to efficiently bring both receiver TTFT and memory below dense prefill. On a long-message workload it is within 0.15 percentage points of dense prefill accuracy, and across the evaluated benchmark--workflow settings, the largest accuracy drop relative to dense prefill is 3.56 percentage points.

These results support the central observation behind AttuneKV: one receiver-side quantity, obtained before any recomputation, decides both where recomputation is worth spending and which transferred KV entries are worth retaining.

Our contributions are threefold. \begin{itemize}
\item We show that recomputation and retention can be decided jointly from a single probe at handoff, which keeps accuracy close to dense prefill with half of the message KV and lower TTFT.
\item We introduce AttuneKV, which makes both decisions before any recomputation without re-prefilling the incoming message or maintaining a persistent KV reference pool. AttuneKV is the first KV handoff method to study how to efficiently bring both receiver TTFT and memory below dense prefill.
\item We evaluate AttuneKV across three benchmarks, three multi-agent communication workflows, and a long-message workload, measuring receiver latency and KV-cache memory together with task quality.
\end{itemize}
\section{DESIGN RATIONALE}
\label{sec:design-rationale}

\begin{figure}[t]
    \centering
    \includegraphics[width=\linewidth]{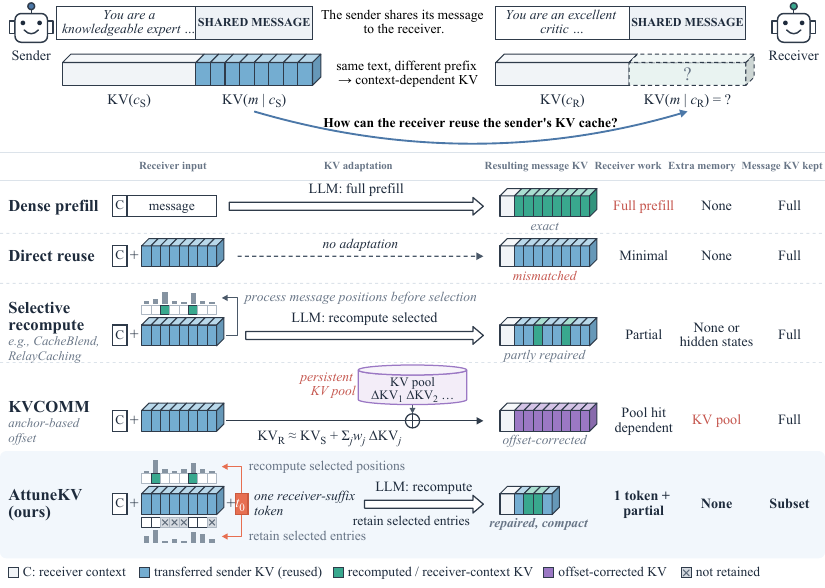}
    \caption{\textbf{Design space for transferred KV reuse.} Existing approaches either recompute the full receiver input, directly reuse sender KV, process message positions before selective correction, or use a persistent KV pool for context-dependent correction. AttuneKV instead uses one existing receiver-suffix token to guide both recomputation and retention, reducing receiver-side computation while keeping only selected transferred KV.}
    \label{fig:design-space}
\end{figure}

Section~\ref{sec:introduction} identifies two decisions over transferred KV. The receiver must decide which positions are worth recomputing and which entries are worth retaining. Let $T$ denote the receiver-owned suffix positions that follow the incoming messages in the formatted receiver prompt, and let $t_0=\min T$ denote the first suffix token.\footnote{In the chat templates used by our models, $t_0$ closes the current user turn: \texttt{<|eot\_id|>} for Llama-3.1-Instruct and \texttt{<|im\_end|>} for Qwen2.5-Instruct. AttuneKV reuses the first token following the final transferred message in the original formatted receiver prompt rather than inserting an additional token.} Because $t_0$ follows the incoming messages, it can attend to the transferred KV together with the preceding receiver context. AttuneKV uses this token to obtain the signals for both decisions. Figure~\ref{fig:design-space} places this design in the broader space of KV reuse methods.

Both decisions can be examined through the attention read produced by $t_0$. For the local analysis, consider one attention head of dimension $d_h$ and let $q\in\mathbb{R}^{d_h}$ denote the query produced by $t_0$. Let $\mathcal{V}$ denote the positions visible to this query, with keys $k_i$ and values $v_i$. The attention weight on position $i$ and the resulting head output are
\begin{equation}
a_i =
\operatorname{softmax}_{j\in\mathcal{V}}
\left(
\frac{q^\top k_j}{\sqrt{d_h}}
\right)_i,
\qquad
o = \sum_{i\in\mathcal{V}} a_i v_i .
\label{eq:attention_output}
\end{equation}

\emph{Receiver attention indicates where recomputation is worth spending, while the attention-output change caused by removing an entry indicates which transferred KV is worth retaining.}

\subsection{RECEIVER ATTENTION FOR RECOMPUTATION}

Suppose recomputing position $i$ changed its cached representation by
$(\Delta k_i,\Delta v_i)$. Holding the query and the other cache rows fixed, the corresponding
first-order change in the attention output is
\begin{equation}
u_i^{\mathrm{rec}}
\simeq
a_i
\left[
\Delta v_i
+
\frac{q^\top \Delta k_i}{\sqrt{d_h}}
(v_i-o)
\right].
\label{eq:recompute_sensitivity}
\end{equation}

This expression follows the attention-output sensitivity used in prior KV-reuse analysis
\citep{yang2025kvshare}. The attention weight $a_i$ scales both the value correction and the
effect of the key correction. A position receiving little receiver attention therefore has limited
first-order influence on this attention read, even if its stored KV differs from the representation
produced under dense receiver prefill. Receiver attention provides a signal that is both
context-dependent and already observable. AttuneKV therefore uses attention as a sensitivity
signal for allocating recomputation rather than attempting to estimate the unavailable correction
itself.

The remaining question is whether one suffix token $t_0$ provides a useful ranking.
We examine 512 training-split GSM8K receiver events, in which the final decision agent reads upstream agent responses and produces the final answer. For each event,
the problem, incoming messages, and receiver input are held fixed.
Specifically, we compare the recomputed positions selected through the first suffix token, full suffix, random choice, and oracle (with dense prefill) in terms of later attention coverage, which is the fraction of later receiver attention to incoming messages that falls on the selected positions. More details are provided in Appendix~\ref{app:attention-coverage}.

At a 10\% selection budget, the median later attention coverage is
42.5\% for recomputed positions selected by the first suffix token, compared with 42.6\%
when using the complete suffix, 54.9\% for the oracle, and 10.0\%
for random selection (Figure~\ref{fig:design-diagnostics}(a)). The first suffix token
therefore achieves nearly the same median coverage as the complete suffix at
this operating point.
The oracle uses later attention on dense-prefilled KV, which does not exist at handoff (Appendix~\ref{app:probe-source}).
Appendix~\ref{app:a100-acquisition} further compares the forward cost and
prediction divergence of the two choices.

\subsection{ATTENTION-OUTPUT CHANGE FOR RETENTION}

Retention requires a different signal because removing an entry acts on attention differently from
updating its representation. Consider removing position $i$ while keeping the query and every
surviving key and value fixed. The remaining attention weights are renormalized. For $a_i<1$,
\begin{equation}
o_{-i}
=
\frac{o-a_i v_i}{1-a_i},
\qquad
u_i^{\mathrm{drop}}
=
o_{-i}-o
=
-\frac{a_i}{1-a_i}(v_i-o),
\qquad
r_i
=
\frac{a_i}{1-a_i}\|v_i-o\|_2 .
\label{eq:rationale-retention}
\end{equation}

\begin{wrapfigure}{R}{0.667\textwidth}
    \centering
    \includegraphics[width=0.5\linewidth]{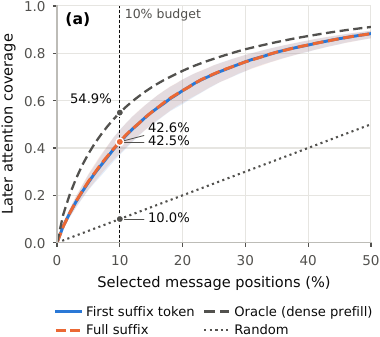}\includegraphics[width=0.5\linewidth]{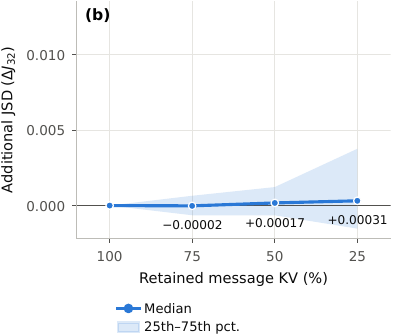}
    \caption{\textbf{Controlled diagnostics for the two receiver-side decisions.}
    (a) Later attention coverage on GSM8K training-split events. Lines show medians across 512 events; shading indicates the interquartile range.
    (b) $\Delta J_{32}$: change in 32-step JSD relative to full retention of the same recomputed cache.}
    \label{fig:design-diagnostics}
\end{wrapfigure}

The last quantity $r_i$ is the local removal sensitivity: the exact magnitude of the single-row
removal effect for this attention read.
It is the eviction score derived in CAOTE \citep{goel2025caote}, exact for removing one entry under a fixed query; a joint removal set $E$ changes the output by $\sum_{i\in E}a_i(o-v_i)/(1-\sum_{i\in E}a_i)$, so $r_i$ serves as a ranking criterion.
Here, the factor $a_i$ measures how strongly the receiver
reads the entry, $v_i-o$ measures how distinct its value contribution is from the current head
output, and $1/(1-a_i)$ accounts for renormalization after removal. Importantly, all three
quantities are already available from the same receiver observation used for recomputation scoring
and from the transferred cache itself. Retention therefore requires no second message-wide forward
and no persistent KV reference pool.
AttuneKV uses $r_i$ to rank transferred KV entries for retention. Section~\ref{sec:method-selection} describes how the per-head scores are aggregated across layers and heads.

To test how much transferred KV can be removed using this ranking before receiver predictions change substantially, we fix the recomputed cache and vary only the retained message KV. We evaluate the same 512 fixed GSM8K receiver events and measure the additional 32-step Jensen--Shannon divergence (JSD) relative to full retention under the same output sequence.

A lower retention ratio results in more memory storage saving and larger spread of additional JSD, which is a fundamental tradeoff.
As shown in Figure~\ref{fig:design-diagnostics}(b), a retention ratio of 50\% retains approximately half of the message KV with only moderate spread of additional JSD. Therefore, we adopt the retention ratio of 50\% as the default operating point hereafter.
\section{AttuneKV}
\label{sec:method}

\begin{figure}[t]
\centering
\includegraphics[width=\textwidth]{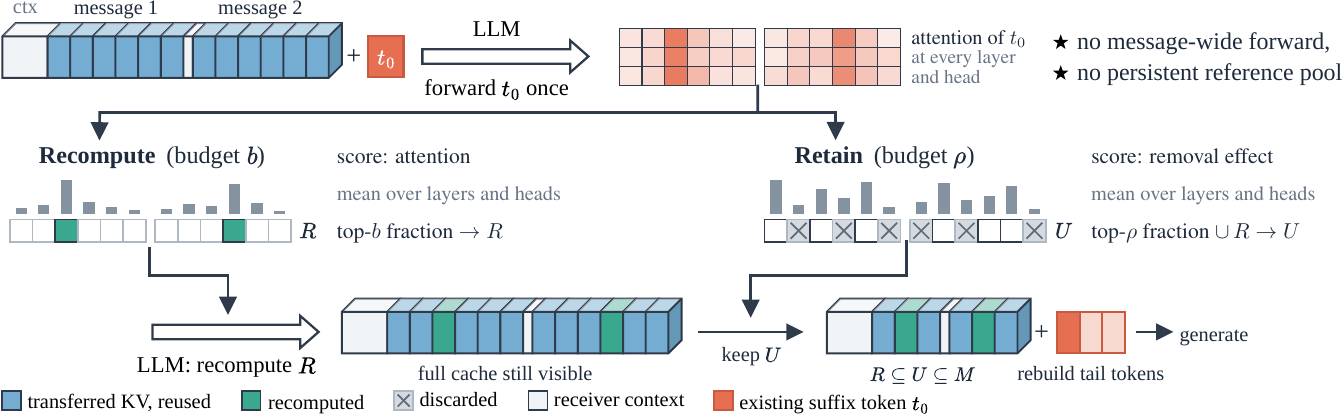}
\caption{\textbf{AttuneKV algorithm overview.} One original receiver-suffix token provides the attention and removal-effect signals used for recomputation and retention. AttuneKV recomputes $R$ while the full message cache remains visible, retains $U$, and rebuilds the original suffix $T$ before generation.}
\label{fig:algorithm-overview}
\end{figure}

Section~\ref{sec:design-rationale} motivates separate signals for recomputation
and retention. AttuneKV aggregates these signals across layers and heads,
then uses them to select which transferred KV positions to recompute and
which entries to retain. Figure~\ref{fig:algorithm-overview} summarizes the
complete handoff.

\subsection{Receiver-Suffix Token Forward}
\label{sec:method-probe}

We consider senders and a receiver that share a model checkpoint and tokenizer.
Let $M$ denote the union of incoming-message positions in the receiver prompt,
excluding receiver-owned context and separators. Using the notation from
Section~\ref{sec:design-rationale}, AttuneKV forwards $t_0$, the first token in
the receiver-owned suffix $T$, to obtain the two receiver-side signals.

Before selection, the receiver prepares its own prefix and intervening prompt
tokens and imports the sender-generated message KV. Imported keys are remapped
from their sender positions to their receiver positions using the model's
rotary position schedule. Values require no positional transformation. Cache
assembly and RoPE position remapping are described in Appendix~\ref{app:method}.

AttuneKV forwards only $t_0$ through the model using this assembled cache.
At layer $\ell$ and query head $h$, let
$q_{t_0}^{\ell h}\in\mathbb{R}^{d_h}$ denote its projected and
position-encoded query. For grouped-query attention, let $g(h)$ map query head
$h$ to the KV head that supplies its keys and values. This forward produces
\begin{equation}
a_i^{\ell h}
=
\operatorname{softmax}_{j\in\mathcal V_{t_0}}
\left(
\frac{
\left\langle
q_{t_0}^{\ell h},
k_j^{\ell,g(h)}
\right\rangle
}{
\sqrt{d_h}
}
\right)_i,
\qquad
o^{\ell h}
=
\sum_{j\in\mathcal V_{t_0}}
a_j^{\ell h}v_j^{\ell,g(h)} ,
\label{eq:probe-attention}
\end{equation}
where $\mathcal V_{t_0}$ is the complete causal domain visible to $t_0$.
The softmax therefore includes receiver-owned context, transferred messages,
separators, and $t_0$ itself. Selection is subsequently restricted to
positions in $M$.

This one forward supplies all quantities required by both decisions.
Recomputation uses the receiver attention $a_i^{\ell h}$. For retention, the
removal sensitivity of Equation~\eqref{eq:rationale-retention}
\citep{goel2025caote} becomes
\begin{equation}
r_i^{\ell h}
=
\frac{a_i^{\ell h}}{1-a_i^{\ell h}}
\left\|
v_i^{\ell,g(h)}-o^{\ell h}
\right\|_2 .
\end{equation}
AttuneKV therefore obtains both signals from the same token forward and does
not perform a second message-wide forward for retention selection.

\subsection{Allocating Computation and Memory}
\label{sec:method-selection}

AttuneKV aggregates the layerwise quantities into separate
token-level scores for recomputation and retention. For each incoming
position $i\in M$, we define
\begin{equation}
s_i^{\mathrm{rec}}
=
\frac{1}{L H_q}
\sum_{\ell=1}^{L}
\sum_{h=1}^{H_q}
a_i^{\ell h},
\qquad
s_i^{\mathrm{ret}}
=
\frac{1}{L H_q}
\sum_{\ell=1}^{L}
\sum_{h=1}^{H_q}
r_i^{\ell h},
\label{eq:method-scores}
\end{equation}
where $L$ is the number of Transformer layers and $H_q$ the number of
query heads. Thus $a_i^{\ell h}$ is the local recomputation sensitivity,
$r_i^{\ell h}$ is the local removal sensitivity, and
$s_i^{\mathrm{rec}}$ and $s_i^{\mathrm{ret}}$ are the deployed
token-level rankings after aggregation.

\paragraph{Recomputation and retention.}
A nominal recomputation fraction $b\in[0,1]$ controls the compute budget,
while a nominal retention fraction $\rho\in[0,1]$ controls how many
positions are selected by the retention score. AttuneKV selects

\begin{equation}
R=
\operatorname{Top}_{\lceil b|M|\rceil}
\bigl(s^{\mathrm{rec}};M\bigr),
\qquad
U=
\operatorname{Top}_{\lceil \rho|M|\rceil}
\bigl(s^{\mathrm{ret}};M\bigr)
\cup R,
\label{eq:method-allocation}
\end{equation}
where $\operatorname{Top}_{x}\bigl(s^{\mathrm{rec}};M\bigr)$ forms a subset of $M$ with top $x$ positions in terms of score $s^{\mathrm{rec}}$.
Thus $R\subseteq U\subseteq M$: every recomputed position is retained,
while the retention score determines which additional transferred entries
are kept. Ranking over the union of
incoming messages allows both budgets to move across senders according
to the receiver observation rather than assigning each message a fixed
quota.

For a fixed model, every retained message position contributes the same
number of KV elements. The realized retained fraction is therefore
$|U|/|M|$, which can exceed $\rho$ when positions in $R$ fall
outside the top-$\rho$ retention selection. We report this realized
fraction and the corresponding message-KV payload. Unless otherwise
stated, AttuneKV uses $b=0.10$ and $\rho=0.50$.

The two budgets control different resources. Increasing $b$ spends more
receiver computation adapting the transferred cache. Increasing $\rho$
preserves more message KV for subsequent generation. Both decisions use
scores obtained from the same receiver-suffix-token forward, while remaining
independently configurable.

\subsection{Cache Execution and Continuation}
\label{sec:cache-execution}

After selecting $R$ and $U$, AttuneKV recomputes $R$ before applying
retention. During this forward, the original incoming-message cache
remains visible, so each selected position can attend to its original
causal predecessors. The newly computed KV replaces the transferred KV
at positions in $R$.

After recomputation, AttuneKV retains updated KV for $R$, reuses the
transferred KV for $U \setminus R$, and removes positions in
$M \setminus U$. Logical token positions are preserved. The temporary KV for $t_0$ is then discarded, and the complete original receiver
suffix $T$, including $t_0$, is rebuilt against the resulting cache
before generation. Appendix~\ref{app:method} gives the cache-assembly,
visibility-mask, and compaction details.
\section{Evaluation}
\label{sec:evaluation}

\subsection{Experimental Setup}
\label{sec:setup}

\begin{wrapfigure}{R}{0.55\textwidth}
\vspace{-8pt}
\centering
\includegraphics[width=\linewidth]{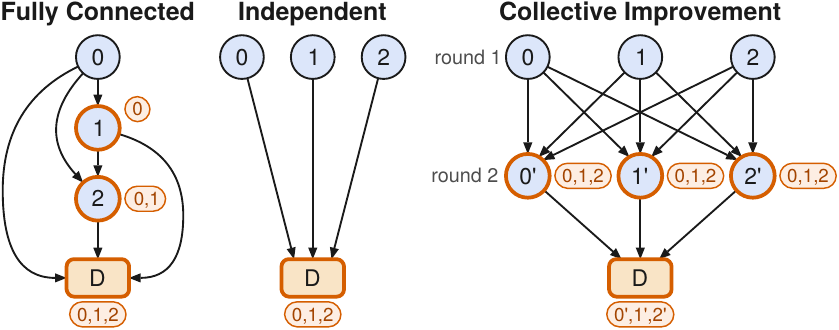}
\caption{Agent workflow configurations. $D$ denotes the decision agent.
Orange rings mark agents that reuse KV, and each tag lists the agents
whose message KV is reused. $k^{\prime}$ is agent $k$ in round 2.}
\label{fig:agent-topologies}
\end{wrapfigure}

\paragraph{Tasks and workflows.}
We evaluate GSM8K and MMLU with Llama-3.1-8B-Instruct and HumanEval with
Qwen2.5-Coder-7B-Instruct
\citep{cobbe2021gsm8k,hendrycks2020mmlu,chen2021humaneval,
dubey2024llama3,hui2024qwen25coder}.
Figure~\ref{fig:agent-topologies} shows three workflows with three solver
agents and a decision agent. In Fully Connected (FC), each solver reads
earlier solver outputs; Independent isolates the solvers; and two-round Collective Improvement (CI2) adds a
second round in which each solver reads all first-round outputs
\citep{kaesberg2025voting}. We compare methods within each workflow using
the same tasks, prompts, model revisions, and decoding settings. We report
accuracy for GSM8K and MMLU and pass@1 for HumanEval.
MMLU uses a fixed subset of 153 questions.

\paragraph{Efficiency workload.}
We evaluate system efficiency using fixed-input MATH traces
\citep{hendrycks2021math} with Llama-3.1-8B-Instruct on an H100 80GB GPU,
covering 512--12,288 incoming tokens. Receiver TTFT includes cache
preparation, token selection, recomputation, suffix rebuilding, and
compaction, while sender preparation and transport are excluded. Reported
handoff memory includes transferred message KV and method-specific
auxiliary state, excluding receiver-owned KV, model weights, and temporary
workspace. Appendix~\ref{app:efficiency-workload} gives the complete timing
and repetition protocol.

\paragraph{Methods and operating points.}
We compare AttuneKV with Dense, Direct Reuse, CacheBlend, EPIC, KVCOMM, and
RelayCaching
\citep{yao2025cacheblend,hu2025epic,ye2025kvcomm,geng2026relaycaching}.
Direct Reuse imports aligned sender KV without recomputation. AttuneKV uses
the first original receiver-suffix token with a recomputation rate of
$b=10\%$ and a retention ratio of $\rho=50\%$. Dense + Retention applies
AttuneKV's retention mask after dense prefill. Recompute-only applies
AttuneKV's recomputation policy while retaining all message KV.

\subsection{Task Quality}
\label{sec:overall-quality}
\label{sec:topology}

Table~\ref{tab:v4-main-quality} reports task quality across the three
workflows. In FC, AttuneKV remains within 3.56 percentage points of Dense
across all three benchmarks while retaining 50.15\%, 51.00\%, and 52.15\%
of the message KV on GSM8K, MMLU, and HumanEval, respectively.
Direct Reuse drops to 25.09\% accuracy on GSM8K and 39.87\% on MMLU while
remaining close to Dense on HumanEval at 82.93\% pass@1, indicating
substantial workload-dependent sensitivity to sender-context KV.
Across Independent and CI2, AttuneKV is above Dense in five of six settings. Sampling over three seeds, AttuneKV and Dense reach comparable MMLU accuracy (Appendix~\ref{app:mmlu-seeds}), and Appendix~\ref{app:native-ttft} reports input length and receiver TTFT of each workflow.
Appendix~\ref{app:eval2026-protocol} gives the complete quality protocol.

\begin{table}[!ht]
\centering
\setlength{\tabcolsep}{4pt}
\caption{Task quality over workflows. GSM8K and MMLU: accuracy (\%); HumanEval: pass@1 (\%). \textbf{Boldfaced numbers} indicate the best results obtained from AttuneKV and the other methods from previous studies.}
\label{tab:v4-main-quality}
\label{tab:v4-topology-quality}
\begin{tabular}{@{}l*{9}{r}@{}}
\toprule
\multirow{2}{*}{Method} & \multicolumn{3}{c}{GSM8K} & \multicolumn{3}{c}{MMLU} & \multicolumn{3}{c}{HumanEval} \\
\cmidrule(lr){2-4}\cmidrule(lr){5-7}\cmidrule(lr){8-10}
& FC $\uparrow$  & Ind. $\uparrow$ & CI2 $\uparrow$ & FC $\uparrow$ & Ind. $\uparrow$ & CI2 $\uparrow$ & FC $\uparrow$ & Ind. $\uparrow$ & CI2 $\uparrow$ \\
\midrule
Dense & 86.43 & 88.40 & 83.02 & 75.82 & 72.55 & 68.63 & 83.54 & 88.41 & 85.98 \\
Dense + Retention & 86.28 & 88.40 & 85.97 & 68.63 & 74.51 & 68.63 & 84.15 & 87.20 & 85.37 \\
Direct Reuse & 25.09 & 85.97 & 78.70 & 39.87 & 70.59 & 67.32 & 82.93 & 81.71 & 87.20 \\
\midrule
\textbf{AttuneKV} & 82.87 & 87.64 & \textbf{85.06} & \textbf{73.86} & 74.51 & \textbf{72.55} & \textbf{84.15} & \textbf{89.02} & 86.59 \\
KVCOMM & 84.46 & 86.28 & 79.45 & 70.59 & \textbf{76.47} & 65.36 & \textbf{84.15} & 88.41 & \textbf{88.41} \\
RelayCaching & \textbf{84.61} & \textbf{87.95} & 80.97 & 66.67 & 73.86 & 62.09 & \textbf{84.15} & 84.76 & 83.54 \\
CacheBlend & 70.74 & 87.49 & 82.03 & 64.05 & 66.01 & 62.09 & 83.54 & 84.76 & 82.32 \\
EPIC & 47.38 & 86.28 & 78.85 & 35.29 & 70.59 & 64.71 & 82.93 & 81.10 & 82.93 \\
\bottomrule
\end{tabular}
\end{table}

\subsection{System Efficiency}
\label{sec:cost-quality}
\label{sec:ttft}

\begin{figure}[!t]
\centering
\includegraphics[width=\linewidth]{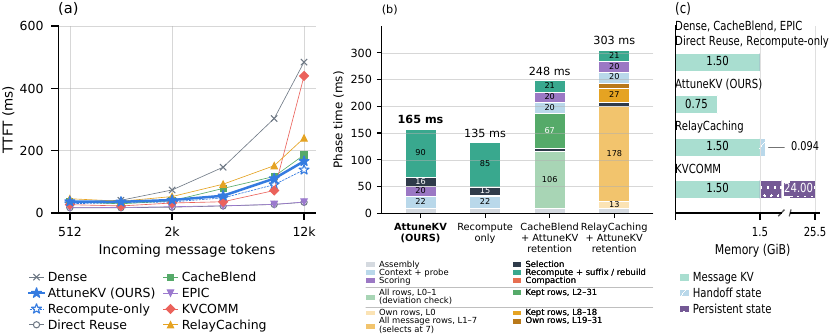}
\caption{\textbf{Receiver latency and cache-state memory (H100).}
(a) Receiver TTFT.
(b) Receiver-side phase breakdown.
(c) Memory storage.}
\label{fig:v4-ttft}
\end{figure}

Figure~\ref{fig:v4-ttft} measures receiver TTFT and cache-state memory
at 12,288 incoming tokens.
We report the mean over five fixed-input MATH tasks of per-task medians across three rotated-order runs. Appendix~\ref{app:efficiency-workload} gives the
complete timing protocol.

\paragraph{Latency scaling.}
As shown in Figure~\ref{fig:v4-ttft}(a), AttuneKV takes \TTFTAttuneKVLongMs{} ms,
compared with \TTFTDenseLongMs{} ms for Dense,
\TTFTCacheBlendLongMs{} ms for CacheBlend,
\TTFTRelayCachingLongMs{} ms for RelayCaching, and
\TTFTKVCOMMLongMs{} ms for KVCOMM.
It corresponds to a
$\TTFTSpeedupDense\times$ speedup over Dense, a $1.45\times$ speedup over RelayCaching, and a $1.12\times$ speedup over CacheBlend.
Notably, CacheBlend and RelayCaching process all message rows through their checking layers before selection, while AttuneKV obtains its selection signal from one receiver-suffix-token forward that attends over the incoming cache.
This demonstrates that AttuneKV is beneficial when the avoided message prefill outweighs receiver-side selection and cache handling overheads.

\paragraph{Retention trades preprocessing for less memory storage.}
From Figure~\ref{fig:v4-ttft}(b), complete
receiver calls take \TTFTAttuneKVProfileMs{} ms for AttuneKV and
\TTFTRecomputeOnlyProfileMs{} ms for Recompute-only. The additional work
comes from retention scoring, selection, and compaction.
Attaching the same retention step to CacheBlend and RelayCaching requires an additional probe after recomputation and adds about 60 ms, against 30 ms for AttuneKV (Figure~\ref{fig:v4-ttft}(b)).
As shown in Figure~\ref{fig:v4-ttft}(c), AttuneKV retains
a median 0.75 GiB of incoming-message KV, compared
with 1.50 GiB for Dense, CacheBlend, EPIC, Direct Reuse, and Recompute-only.
Besides, RelayCaching stores another 0.094 GiB of transferred
hidden states, while KVCOMM's persistent anchor pool occupies about
24 GiB in this workload.
Namely, AttuneKV reduces the message KV kept for decoding by $2.0\times$ relative to Dense, while KVCOMM additionally keeps a persistent anchor pool that grows from 18.0 to 28.5 GiB.

\paragraph{KVCOMM depends on anchor-pool outcomes.}
KVCOMM's sender-side anchor gate is outside receiver TTFT, while receiver
weighting, KV updates, and miss processing are included. A miss requires contextual recomputation and
anchor insertion, whereas a hit still performs anchor weighting and KV
updates.
Its anchor hit rate falls from 100\% at 512 tokens to 60\% at 12{,}288 tokens.
Appendix~\ref{app:efficiency-workload} specifies the pool
warmup, lifetime, and timed operations.

\subsection{Component Analysis}
\label{sec:component-analysis}

Table~\ref{tab:v4-components} compares AttuneKV with ablations that
remove policy-selected recomputation or retain all message rows.
On GSM8K test questions, removing policy-selected recomputation
reduces accuracy from 82.9\% to 24.9\%; MMLU accuracy decreases from 73.9\% to
36.6\%; HumanEval pass@1 changes from 84.1\% to 83.5\%. Retaining all message rows gives 83.7\% accuracy on GSM8K, 74.5\% accuracy on MMLU, and 83.5\% pass@1 on HumanEval.

\begin{table}[!ht]
\centering
\setlength{\tabcolsep}{5pt}
\caption{Component ablations. GSM8K and MMLU: accuracy (\%); HumanEval: pass@1 (\%). Retained KV reports the token-weighted
message-KV fractions in GSM8K / MMLU / HumanEval.}
\label{tab:v4-components}
\begin{tabular}{lrrrl}
\toprule
Method & GSM8K & MMLU & HumanEval & Retained KV (\%) \\
\midrule
AttuneKV & 82.9 & 73.9 & 84.1 & 50.2 / 51.0 / 52.2 \\
No recomputation & 24.9 & 36.6 & 83.5 & 50.3 / 50.8 / 52.4 \\
Recompute-Only & 83.7 & 74.5 & 83.5 & 100.0 / 100.0 / 100.0 \\
\bottomrule
\end{tabular}
\end{table}

\subsection{Long-Message Handoff}
\label{sec:long-message}

To measure accuracy and efficiency in the same run, the four GSM8K-FC agents solve sets of up to 16 GSM8K test problems per call (83 sets, 1{,}319 answers), and each later agent reads all earlier solutions. Table~\ref{tab:long-message} reports accuracy and receiver TTFT at the decision agent; input lengths differ across methods, so speed is compared at matched inputs in Figure~\ref{fig:v4-ttft}. AttuneKV is within 0.15 percentage points of Dense accuracy while keeping half of the message KV, and the last rows bring the baselines to the same capacity (Appendix~\ref{app:long-message}).

\begin{table}[t]
\centering
\caption{Long-message handoff at the decision agent on one H100. Input tokens and TTFT are means under each method.}
\label{tab:long-message}
\begin{tabular}{@{}lrrr@{}}
\toprule
Method & Acc. (\%) & Input tokens & TTFT (ms) \\
\midrule
Dense & 77.10 & 10{,}911 & 432.87 \\
Dense $\rightarrow$ AttuneKV retention & 76.42 & 9{,}928 & 481.84 \\
Direct Reuse & 38.82 & 8{,}039 & 18.05 \\
\midrule
\textbf{AttuneKV} & \textbf{76.95} & 9{,}715 & 112.92 \\
KVCOMM & 76.27 & 9{,}055 & 185.67 \\
RelayCaching & 76.35 & 8{,}674 & 122.74 \\
CacheBlend & 75.21 & 7{,}817 & 92.44 \\
EPIC & 55.57 & 6{,}755 & 18.18 \\
\midrule
Recompute-only & 76.35 & 9{,}287 & 93.13 \\
\midrule
RelayCaching $\rightarrow$ AttuneKV retention & 73.24 & 9{,}674 & 169.84 \\
CacheBlend $\rightarrow$ AttuneKV retention & 71.87 & 8{,}657 & 135.36 \\
RelayCaching + KV-deviation retention & 73.01 & 8{,}981 & 146.19 \\
CacheBlend + KV-deviation retention & 68.54 & 9{,}250 & 114.79 \\
\bottomrule
\end{tabular}
\end{table}
\section{Related Work}
\label{sec:related}

\paragraph{Cross-context KV reuse and handoff.}
CacheBlend selectively recomputes cached chunks, while EPIC uses position-independent encoding with boundary treatment \citep{yao2025cacheblend,hu2025epic}. KVShare uses attention-weighted representation deviation, ProphetKV uses user-query-driven selective recomputation, and QCFuse reduces the cost of query-aware selection through chunk-anchor probing and critical-layer profiling \citep{yang2025kvshare,wang2026prophetkv,yan2026qcfuse}. These systems obtain or correct reusable KV under a new request, with selection mechanisms designed around precomputed or service-side cached contexts. In multi-agent settings, KVCOMM estimates context-dependent offsets from a persistent KV reference pool, while RelayCaching carries sender-side intermediate states through a detection range before selective correction \citep{ye2025kvcomm,geng2026relaycaching}. AttuneKV targets runtime sender-generated message KV. Unlike CacheBlend, KVCOMM, and RelayCaching, which keep every message entry, it uses one receiver observation for both recomputation and retention, and it needs neither the receiver-context representation of KVShare nor the user query and prebuilt anchors of ProphetKV and QCFuse.

ReToken trains a retrieval embedding to select visual tokens from a prefilled KV cache \citep{xiao2026retoken}. KV-PRM trains LoRA parameters and uses an existing question-mark token to read the cache \citep{kuang2026kvprm}. AttuneKV keeps model parameters fixed and uses an existing receiver-suffix token to score both recomputation and retention.

\paragraph{KV retention.}
KV-cache eviction methods retain a subset of KV using attention-derived or
value-aware importance signals. H$_2$O, Scissorhands, SnapKV, FastGen, and
PyramidKV use attention or structural cues, while VATP and CAOTE explicitly
incorporate value information or attention-output error
\citep{zhang2023h2o,liu2023scissorhands,li2024snapkv,ge2023fastgen,
cai2024pyramidkv,guo2024vatp,goel2025caote}. These methods evict entries from a model's own history, where the queries and the cache share one context. AttuneKV adopts the removal score derived in CAOTE for handoff, where a receiver with a different prefix reads the sender's cache, and decides recomputation and retention from the same one-token forward. At the communication-graph level, prior work optimizes which agents exchange messages by searching, pruning, or dynamically constructing inter-agent communication edges and topologies \citep{zhuge2024gptswarm, zhang2025agentprune, zhang2025gdesigner, leong2025amas, yun2026graphofagents}. AttuneKV operates within messages that are transferred, deciding which KV entries to recompute and retain at the receiver.
\section{Conclusion}
We presented AttuneKV, a receiver-aware KV-cache handoff method built on the observation that recomputation and retention are decided by one quantity, where the receiver's later attention falls on the transferred message. AttuneKV observes this quantity by forwarding one existing suffix token before any recomputation, using it to prioritize context-dependent KV recomputation and to identify transferred entries that can be removed. At 12,288 incoming tokens, AttuneKV achieves a 2.92$\times$ receiver-TTFT speedup over dense prefill, 1.45$\times$ over RelayCaching, and 1.12$\times$ over CacheBlend, while retaining half of the transferred message KV. AttuneKV is the first KV handoff method to study how to efficiently bring both receiver TTFT and memory below dense prefill. Future work can extend this approach to dynamically adapt recomputation and retention decisions across multi-round interactions and changing system resource budgets.

\clearpage
\section*{AI Use Statement}
We used generative AI tools, including ChatGPT, Codex, and Claude, to assist with research methodology and experiment design, software implementation and debugging, mathematical derivations and technical checks, analysis and interpretation of experimental results, literature search and summarization, figure and artifact preparation, and manuscript drafting and editing. AI-assisted code was tested against the experiment and validation pipelines; quantitative claims were checked against recorded experiment outputs and aggregation results; mathematical statements were reviewed against the stated derivations; and literature claims were checked against the cited primary sources. The authors reviewed all AI-assisted work and take responsibility for the final content of the submission.

\section*{Reproducibility statement}
Implementation and experimental details, including workloads, prompts,
evaluation protocols, method and baseline configurations, and resource
accounting, are provided in Appendices A--E. An implementation
and supporting artifacts are available at
\url{https://github.com/hungchun0201/attunekv-release}.

\clearpage
\appendix
\raggedbottom
\FloatBarrier
\section{Controlled Receiver Diagnostics}
\label{app:controlled-diagnostics}

\label{app:frozen-protocol}
The diagnostics in Section~\ref{sec:design-rationale} use 512 fixed GSM8K
final-receiver events from the training split, which is disjoint from the test split used in Table~\ref{tab:v4-main-quality}. Each event supplies the same recorded upstream
messages, sender contexts, and receiver token sequence to every
condition. Message KV is reconstructed by teacher-forcing the recorded
message under its sender context and relocating its keys to the receiver's
logical positions. Receiver-owned prefix and gap KV are taken from dense prefill. This keeps the
incoming messages and receiver prompt fixed while changing only the receiver's
selection or retention decision.

The diagnostic subset comprises the first 512 questions ordered by the
SHA-256 digest of the UTF-8 string
\texttt{section2-scaleup|gsm8k|<question-id>}.

Each condition rebuilds the complete receiver suffix after its cache
intervention, then measures next-token predictions along the same
teacher-forced dense-prefill continuation. Let $P^\star$ and $P_C$ denote
the dense-prefill and candidate distributions and $y^\star$ the shared
continuation. Here, $x$ is the receiver input and $C$ is the candidate cache.
We average full-vocabulary, base-2 Jensen--Shannon divergence:
\begin{equation}
J_H(C)
=
\frac{1}{H}
\sum_{t=1}^{H}
\operatorname{JSD}_2
\left(
P^\star(\cdot \mid x,y^\star_{<t}),
P_C(\cdot \mid x,y^\star_{<t})
\right),
\label{eq:diagnostic_jsd}
\end{equation}
with $H=32$.

\subsection{Coverage of later receiver attention}
\label{app:attention-coverage}
Figure~\ref{fig:design-diagnostics}(a) compares rankings obtained from the
first original suffix token and the complete original suffix. The
full-suffix condition averages its observed attention across the suffix
query rows. At each selection budget, coverage is the fraction of later receiver attention
under dense prefill that falls on the selected message positions. Attention to receiver-owned positions is outside this
coverage denominator. The offline hindsight ranking uses the later attention itself. Random selection provides the uninformed reference.

\subsection{One-token versus full-suffix probing}
\label{app:a100-acquisition}

A separate control measures probing cost on an H100 80GB using
Llama-3.1-8B-Instruct in BF16. It replays the same 512 events, compares one
original suffix token with the complete original suffix, and retains all
message KV. The median original suffix length is five tokens.
Both conditions select $\lceil0.10|M|\rceil$ positions for recomputation and
use a shared 32-step dense-reference history within each event.

Timing includes the probe forward and per-query attention extraction. It
excludes cache preparation, query averaging, ranking, recomputation, and
fidelity evaluation. Each condition receives two warmups and three
synchronized timed calls per event. Table~\ref{tab:a100-acquisition}
reports the median of the event-wise timing medians and the mean
$J_{32}$.

\begin{table}[htbp]
\centering
\caption{Probing latency and prediction divergence on 512 fixed receiver
events. Both conditions use full message-KV retention.}
\label{tab:a100-acquisition}
\begin{tabular}{lrr}
\toprule
Probe & Median latency (ms) & Mean $J_{32}$ \\
\midrule
First original suffix token & 20.8 & 0.0423 \\
Complete original suffix & 29.2 & 0.0428 \\
\bottomrule
\end{tabular}
\end{table}

The paired full-suffix minus one-token latency difference has median
8.4~ms and a 95\% bootstrap interval of $[8.1,8.8]$~ms. The paired
mean $J_{32}$ difference is 0.0005, with interval $[0.0001,0.0011]$.
These intervals use 10,000 paired event-bootstrap resamples with seed
20260924. Resampling preserves both conditions from each event. The
positive interval indicates higher mean prediction divergence for the
complete suffix in this control.

\subsection{Probe sources and the oracle}
\label{app:probe-source}

Table~\ref{tab:probe-source} adds a probe that re-forwards the tokens of the task statement after the messages, on the same 512 events. This probe selects positions that overlap with the one-token selection by 45.3\%, covers less later attention, and takes longer to obtain.
The oracle in Figure~\ref{fig:design-diagnostics}(a) is a hindsight bound: it ranks positions by the later attention itself, measured over 32 decoding steps on the dense-prefilled message KV. Both ingredients are unavailable at handoff, where only KV computed under the sender's prefix exists and the receiver-owned suffix holds a few chat-template tokens (a median of five for Llama-3.1-8B-Instruct), so obtaining more queries would require decoding. The full-suffix probe uses every query available at handoff and gains 0.1 points over one token, which places the remaining gap in these two missing sources of information.

\begin{table}[H]
\centering
\caption{Probe sources on 512 fixed receiver events at a 10\% selection budget. Tokens is the median probe length, and overlap is measured against the positions selected by the first suffix token. Probe time is the median of five runs on an H100 and is measured separately from Table~\ref{tab:a100-acquisition}.}
\label{tab:probe-source}
\begin{tabular}{@{}lrrrr@{}}
\toprule
Probe & Tokens & Coverage (\%) $\uparrow$ & Overlap (\%) & Time (ms) $\downarrow$ \\
\midrule
\textbf{First suffix token} & 1 & \textbf{42.5} & -- & \textbf{21.2} \\
Complete suffix & 5 & 42.6 & 92.4 & 31.6 \\
Task statement & 54.5 & 27.7 & 45.3 & 82.4 \\
\bottomrule
\end{tabular}
\end{table}

\subsection{Retention scores}
\label{app:retention-scores}

Table~\ref{tab:retention-scores} compares retention scores at $\rho=50\%$ on the 512 GSM8K-FC decision-agent events, with the probe, recomputed set, recomputed cache, and number of retained entries fixed. The three attention-based scores reach comparable accuracy, and all of them give a lower $\Delta J_{32}$ than random retention. AttuneKV uses the removal criterion because it is the exact single-entry removal error and comes from the same probe as the recomputation ranking. The contribution of AttuneKV therefore lies in obtaining the recomputation and retention decisions jointly from one probe, with the removal criterion adopted from CAOTE.

\begin{table}[H]
\centering
\caption{Retention scores at $\rho=50\%$ on 512 GSM8K-FC decision-agent events.}
\label{tab:retention-scores}
\begin{tabular}{@{}lrr@{}}
\toprule
Retention score & Median $\Delta J_{32}$ $\downarrow$ & Acc. (\%) $\uparrow$ \\
\midrule
\textbf{Removal (AttuneKV)} & \textbf{0.00017} & \textbf{82.4} \\
VATP style & 0.00021 & 82.4 \\
Attention only & 0.00034 & 82.2 \\
Random & 0.00261 & 81.8 \\
\bottomrule
\end{tabular}
\end{table}

\subsection{Stability of the retention set during decoding}
\label{app:retention-stability}

\begin{figure}[H]
\centering
\includegraphics[width=0.7\linewidth]{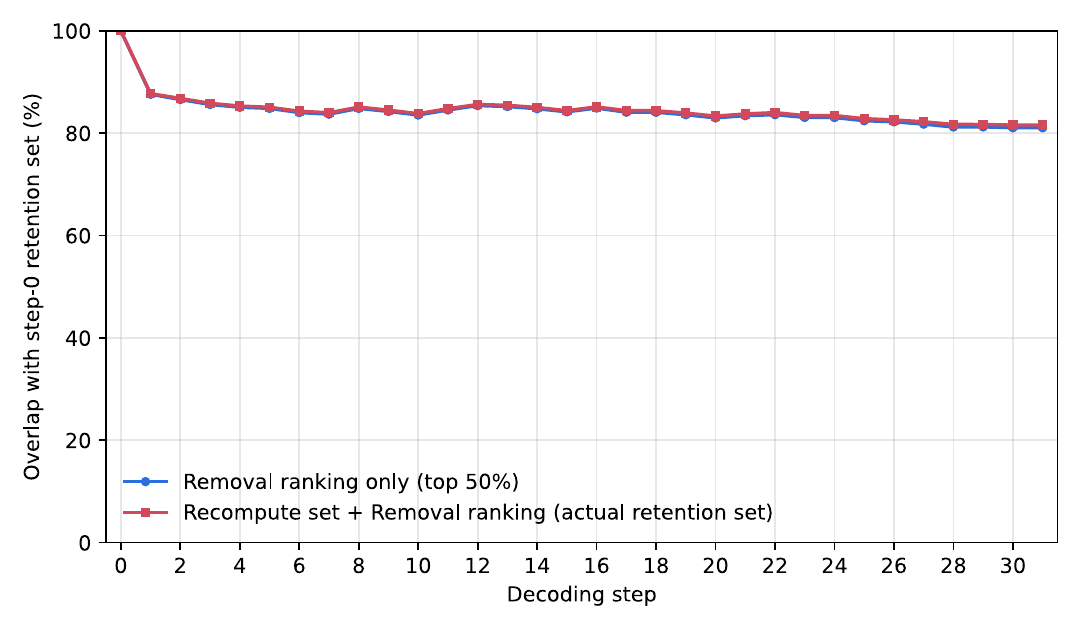}
\caption{Overlap between the retention set recomputed at each decoding step and the set chosen at handoff ($\rho=50\%$, 512 GSM8K-FC decision-agent events).}
\label{fig:retention-stability}
\end{figure}

Figure~\ref{fig:retention-stability} recomputes the retention set at every decoding step with that step's query on the fixed imported KV and reports its overlap with the set chosen at handoff, averaged over the 512 events. The overlap stays above 80\% through step 31, where it is 81\% for the removal ranking alone and 82\% for the actual retention set, which also contains the recomputed positions. For longer outputs, the long-message workload shows that retention does not reduce accuracy (Table~\ref{tab:long-message}).

\FloatBarrier
\section{Evaluation Details}
\label{app:eval2026-protocol}

\subsection{Benchmarks, workflows, and execution settings}
\label{app:protocols}
\label{app:eval2026-hardware}
GSM8K and MMLU use Llama-3.1-8B-Instruct; HumanEval uses
Qwen2.5-Coder-7B-Instruct. Within each benchmark--workflow setting, methods share task IDs, model
and tokenizer revisions, role prompts, and decoding settings.

Figure~\ref{fig:agent-topologies} shows the workflows. In FC, each role
reads all earlier outputs; Independent roles solve the task separately.
CI2 adds a second round in which each role reads all first-round outputs,
including its own. The decision agent reads the final role outputs.
Each method generates its own upstream messages and KV.
Appendix~\ref{app:prompt-design} provides the prompts.

All three benchmarks use BF16, batch size one, greedy decoding, seed 42,
and an 8,192-token generation cap per call.
MMLU uses a fixed subset of 153 questions. Greedy decoding has no sampling variance, so we also report MMLU with sampling (temperature 0.6, top-$p$ 0.9) over three seeds as mean $\pm$ standard deviation (Table~\ref{tab:mmlu-seeds}).
Stop tokens comprise the
tokenizer's EOS IDs and its \texttt{eot\_id} or \texttt{im\_end} token
when present; additional generation-configuration stop IDs are not
inherited. System timing uses the separate fixed-input
H100 workload in Appendix~\ref{app:efficiency-workload}.

\subsection{Methods and component controls}
\label{app:eval2026-adapters}
\label{app:baselines}
All methods are integrated into a common evaluation workflow.
CacheBlend, EPIC, and RelayCaching retain all incoming-message KV.
Table~\ref{tab:baseline-config} summarizes their operating points.

\begin{table}[htbp]
\centering
\small
\setlength{\tabcolsep}{5pt}
\begin{tabular}{@{}p{0.20\linewidth}p{0.75\linewidth}@{}}
\toprule
Method & Configuration \\
\midrule
AttuneKV & One suffix token; $b=0.10$, $\rho=0.50$; global selection with no neighborhood expansion. \\
CacheBlend & Check layers 0 and 1; continue with the top $\max(1,\lfloor0.10|M|\rfloor)$ message rows. \\
EPIC & LegoLink-2: first $\min(2,n_j)$ positions per message. \\
RelayCaching & $(L_{\mathrm{start}},L_{\mathrm{det}},L_{\mathrm{end}})=(1,3,18)$ for Llama-3.1-8B and $(3,4,22)$ for Qwen2.5-Coder-7B; no fixed token quota. \\
KVCOMM & 20 anchors per sender slot; $\gamma=0.3$; nucleus-update parameter $p=0.9$. \\
\bottomrule
\end{tabular}
\caption{Configurations of the evaluated implementations. Layer indices are zero-based.}
\label{tab:baseline-config}
\end{table}

\paragraph{Reference and component controls.}
Dense prefills the complete receiver input; Direct Reuse imports aligned
sender KV without message recomputation. Recompute-only uses AttuneKV's
recomputation policy with full retention. Dense + Retention selects $U$
from the imported cache using AttuneKV's rule, densely encodes the input
through the last message, applies the fixed mask, and rebuilds the suffix.
Receiver-owned prompt assembly follows Appendix~\ref{app:method:alignment}.

\paragraph{Selective-recomputation baselines.}
CacheBlend ranks squared fresh-versus-imported value deviation at layer 1,
summed over KV heads and dimensions in the model dtype
\citep{yao2025cacheblend}. Receiver-owned rows remain active, while
unselected message rows retain imported KV. EPIC recomputes its selected
positions through every layer and reuses the remaining rows \citep{hu2025epic}.
RelayCaching starts from sender hidden states and selects rows using value
cosine deviation in the model dtype, sender influence, and trailing
positions \citep{geng2026relaycaching}. Detection is deferred when mean
deviation is below $10^{-6}$; an empty deviation set selects no message
rows. Sender hidden states and influence are reconstructed by
teacher-forcing recorded messages under their sender prompts.
Receiver-owned rows remain active across layers.

\paragraph{KVCOMM.}
Each anchor stores independently encoded message KV and consuming-role
offsets \citep{ye2025kvcomm}. Insufficient compatible anchors or a rejected
entropy gate based on base-value distances triggers contextual prefill
and an anchor update. Correction uses separate K/V weights over all
eligible anchors; layer 0 retains base KV. Anchors must cover the message
length, and replacing a base token layout invalidates its offsets.
Nucleus updates use counters. With task-inlined receiver prompts, prefix
and gap KV is computed directly; anchor-based offset correction operates
on transferred message KV. GSM8K quality evaluation uses four chunks
with fresh pools; MMLU and HumanEval each use a continuous pool.
Timing uses the warmup protocol below.

\subsection{Task grading}
\label{app:eval2026-grading}
GSM8K uses normalized numeric-answer matching; MMLU compares the extracted
A--D option with the gold answer. HumanEval extracts one final program
from the first Python code fence, otherwise the first code fence or full
output, and runs the canonical tests without retries. The Python~3.9.21
grader enforces 30-second CPU and 32-second elapsed-time limits, 512~MiB
per-process and aggregate-memory limits, and a 16-process limit.
Intermediate feedback uses docstring examples. Parse failures, incorrect
outputs, timeouts, and resource-limit failures count as incorrect;
generation-cap outputs are graded normally.

\subsection{Fixed-input efficiency workload}
\label{app:efficiency-workload}
\label{app:handoff-cost}
The efficiency experiment replays MATH trace windows with
Llama-3.1-8B-Instruct in BF16, batch size one, on an H100 80GB. The timed
receiver reads two message windows with nominal combined lengths of
512, 1,024, 2,048, 4,096, 8,192, and 12,288 tokens. Each length uses the
same tasks, receiver prompts, and message tokens across methods.
Realized token counts determine quotas and payload. Sender KV and
RelayCaching's auxiliary sender states are prepared before timing.
Appendix~\ref{app:prompts-math} gives the timed receiver prompt.

\paragraph{Warmup and aggregation.}
We repeat the full sweep three times with rotated method order. Each
method--length--task observation is the median across sweeps, and each
curve point is the mean across tasks. Stateless methods
receive two device warmups. KVCOMM starts a fresh pool at each length
and sweep, processes eight distinct warmup tasks, and then processes the
measured tasks without resetting its pool.

\paragraph{Timing boundary.}
Receiver TTFT starts before sender-KV lookup and cache assembly and ends
after first-token logits and required compaction, with device
synchronization at both boundaries. It includes receiver-owned prompt
processing, scoring, selection, recomputation, suffix rebuilding, runtime
dispatch, and allocation overheads. Model loading, tokenization, sender
preparation, and transport are excluded. KVCOMM's sender-side anchor gate
is outside this boundary, while receiver weighting, KV updates, miss
recomputation, and anchor insertion are inside it.

\paragraph{Optimized execution.}
Reuse methods share persistent serving buffers and select masked
attention kernels by shape; Dense uses causal prefill. Receiver-owned
forwards and scoring use CUDA graphs captured during warmup and
compiled fused kernels. AttuneKV's fused execution is described in
Appendix~\ref{app:method:gather}.

\paragraph{Phase profile and stored state.}
Figure~\ref{fig:v4-ttft}(b) profiles one prompt with 12,288 message tokens,
129 prefix/gap tokens, and five suffix tokens, using five repetitions
after two warmups. It reports CUDA-event phase medians and a separately
measured wall-clock total. The first forward includes receiver-owned
rows, and the selected-row forward includes suffix rebuilding.
On this prompt RelayCaching's mean deviation stays below the $10^{-6}$ threshold until layer 7, so its detection is deferred from layer 3 and selection takes place at layer 7.
Figure~\ref{fig:v4-ttft}(c) reports component-wise memory medians over
tasks.

Following the RelayCaching protocol, messages in this workload are cropped to fixed lengths, so these traces measure cost and have no gradable answer. Anchor hit rates for KVCOMM are 100\% at 512 and 1{,}024 tokens, 80--90\% from 2{,}048 to 8{,}192 tokens, and 60\% at 12{,}288 tokens. At this longest point, 6 of 10 sender-slot lookups hit an anchor; the one request whose lookups all hit takes 105 ms, and the four requests with a miss take 506--612 ms. One anchor occupies about 1.5 GiB, and the pool has a median of 24.0 GiB over the measured requests.

\subsection{MMLU with sampling}
\label{app:mmlu-seeds}

\begin{table}[H]
\centering
\caption{MMLU accuracy (\%) with sampling (temperature 0.6, top-$p$ 0.9) over three seeds (42, 43, 44) on 153 questions, mean $\pm$ standard deviation.}
\label{tab:mmlu-seeds}
\begin{tabular}{@{}lccc@{}}
\toprule
Method & FC & Ind. & CI2 \\
\midrule
Dense & $67.8\pm2.9$ & $71.9\pm1.7$ & $71.1\pm1.6$ \\
Dense + Retention & $66.9\pm2.5$ & $73.0\pm1.4$ & $71.8\pm2.4$ \\
Direct Reuse & $37.5\pm2.1$ & $68.0\pm3.4$ & $66.8\pm0.2$ \\
\midrule
\textbf{AttuneKV} & $66.2\pm0.4$ & $73.9\pm1.3$ & $71.0\pm2.9$ \\
KVCOMM & $69.5\pm2.5$ & $70.2\pm0.4$ & $63.5\pm2.3$ \\
RelayCaching & $67.5\pm0.4$ & $73.4\pm2.5$ & $67.9\pm1.3$ \\
CacheBlend & $59.3\pm2.0$ & $63.8\pm3.1$ & $70.5\pm1.5$ \\
EPIC & $36.2\pm3.9$ & $66.7\pm3.3$ & $67.9\pm0.2$ \\
\bottomrule
\end{tabular}
\end{table}

\subsection{Input Length and Receiver TTFT on the Benchmark Workflows}
\label{app:native-ttft}

Table~\ref{tab:native-ttft} reports the decision agent's mean input length and mean receiver TTFT on the nine benchmark--workflow settings of Table~\ref{tab:v4-main-quality}, measured on one H100.
Each method runs its own workflow, so the messages a receiver reads are generated under that method and the input lengths differ between methods.
The TTFT values therefore reflect both the message length and the handoff method, and efficiency is compared across methods at matched inputs in Figure~\ref{fig:v4-ttft}.

\begin{table}[H]
\centering
\caption{Decision-agent input length and receiver TTFT on the workflows of Table~\ref{tab:v4-main-quality} (H100).}
\label{tab:native-ttft}
\begin{tabular}{@{}llrrrr@{}}
\toprule
 & & \multicolumn{2}{c}{Dense} & \multicolumn{2}{c}{AttuneKV} \\
\cmidrule(lr){3-4}\cmidrule(lr){5-6}
Benchmark & Workflow & Input tokens & TTFT (ms) & Input tokens & TTFT (ms) \\
\midrule
GSM8K & FC & 1{,}111 & 46.4 & 1{,}358 & 37.7 \\
GSM8K & Ind. & 1{,}157 & 46.8 & 1{,}157 & 37.4 \\
GSM8K & CI2 & 3{,}725 & 130.8 & 2{,}021 & 40.0 \\
MMLU & FC & 1{,}259 & 48.9 & 1{,}186 & 37.6 \\
MMLU & Ind. & 1{,}938 & 71.2 & 1{,}938 & 40.5 \\
MMLU & CI2 & 3{,}560 & 119.4 & 2{,}927 & 45.1 \\
HumanEval & FC & 825 & 38.5 & 977 & 36.6 \\
HumanEval & Ind. & 1{,}193 & 47.2 & 1{,}193 & 37.5 \\
HumanEval & CI2 & 1{,}221 & 48.6 & 1{,}242 & 37.8 \\
\bottomrule
\end{tabular}
\end{table}

\subsection{Long-Message Workload}
\label{app:long-message}
\label{app:attention-split}

Each task is a set of up to 16 GSM8K test problems with a generation cap of 600 tokens per problem, and 83 sets give 1{,}319 graded answers at the decision agent. Each agent writes a full solution for every problem and each later agent reads all earlier solutions (Appendix~\ref{app:prompts-gsm8k-fcset} gives the prompts). An answer is read from the line \texttt{Answer $i$: <number>} of the graded agent and compared with the reference of problem $i$; a missing line counts as incorrect. Every method runs the complete FC workflow on the same sets and applies its handoff at every receiver, so the messages a receiver reads are generated under that method and their lengths differ across methods.

CacheBlend and RelayCaching decide recomputation only. The variants \emph{X $\rightarrow$ AttuneKV retention} run method X, forward one additional probe on its recomputed cache, and keep the same number of entries as AttuneKV using the removal score; \emph{Dense $\rightarrow$ AttuneKV retention} attaches the same retention step to Dense. The variants \emph{X + KV-deviation retention} instead keep the half of the message entries whose KV changed least under X's own deviation signal. At equal capacity the four variants reach 68.5--73.2\% accuracy against 76.95\% for AttuneKV, and obtaining their retention ranking requires an additional probe after recomputation, which at matched 12{,}288-token inputs brings their receiver time to 248 and 303 ms against 165 ms for AttuneKV (Figure~\ref{fig:v4-ttft}(b)).

\begin{figure}[H]
\centering
\includegraphics[width=\linewidth]{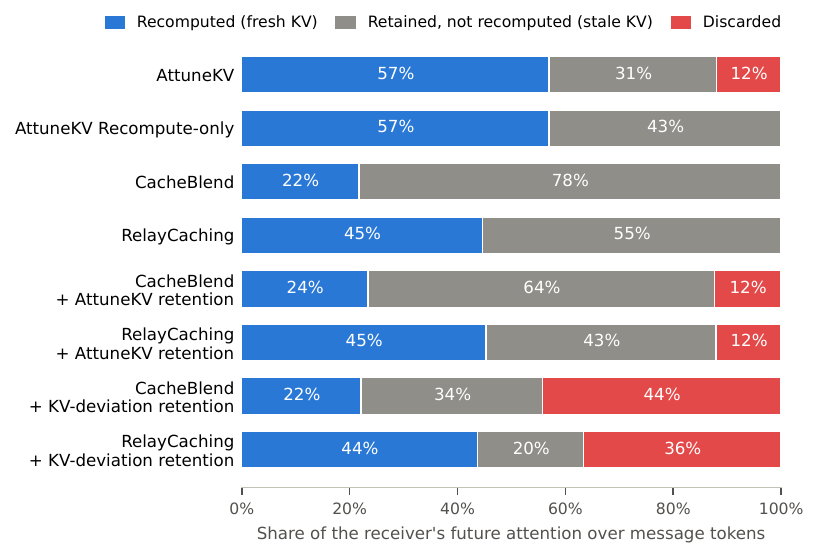}
\caption{Share of the decision agent's later attention over message tokens that falls on recomputed, retained but not recomputed, and discarded entries in the long-message workload (80 task sets; the three longest, of about 30K tokens each, are excluded).}
\label{fig:attention-split}
\end{figure}

Figure~\ref{fig:attention-split} splits the decision agent's later attention over message tokens, defined as in Figure~\ref{fig:design-diagnostics}(a), into the share on recomputed entries, on entries kept without recomputation, and on discarded entries. With a 10\% recomputation budget AttuneKV recomputes the entries that receive 57\% of later attention, whereas CacheBlend covers 22\% with the same budget and RelayCaching covers 45\% while recomputing about 16\% of the positions. After AttuneKV's retention step, 64\% and 43\% of later attention therefore still falls on entries computed under the sender's context for the two baselines, compared with 31\% for AttuneKV. The retention criterion matters as well: the removal score discards entries that receive 12\% of later attention, whereas KV-deviation retention discards entries that receive 36--44\%.

\FloatBarrier
\section{Handoff Preparation and Execution}
\label{app:method}
This appendix specifies cache assembly, score computation, and selected
execution for the method in Section~\ref{sec:method}.

\subsection{Cache assembly definition}
\label{app:method:alignment}
Let the receiver prompt contain tokens $x_0,\ldots,x_{S-1}$ and ordered,
non-overlapping message spans $[s_j,e_j)$ for $j=1,\ldots,J$. Define
\[
M=\bigcup_{j=1}^{J}[s_j,e_j),\qquad
C_{\mathrm{pre}}=[0,s_1),\qquad
C_{\mathrm{gap}}=[s_1,e_J)\setminus M,\qquad
T=[e_J,S).
\]
Intervals denote sets of integer token positions, and $M$ and $T$ are
nonempty.

The receiver prompt is assembled at the token level, as in KVCOMM and RelayCaching \citep{ye2025kvcomm, geng2026relaycaching}. Each template segment is tokenized on its own, and each incoming message contributes exactly the token ids its sender generated. Every position in $M$ therefore has a cached row in its sender's generation cache, and the dense baseline prefills the same token sequence.

In task-quality workflows, each method transfers message KV produced by
its own upstream generation. The sender forwards the final sampled
token before extracting its KV, since sampling alone does not create a
cache row for that token. For a compacted sender cache, physical offsets locate generated rows and
logical source positions determine the RoPE remapping applied after transfer. The receiver computes $C_{\mathrm{pre}}$, inserts
message KV in causal order, and processes $C_{\mathrm{gap}}$ against
the cache assembled so far. The source cache is not modified and can be
used by other receivers.

\subsection{Logical positions and RoPE remapping}
\label{app:method:positions}
Under a fixed rotary schedule, a post-RoPE key at source position $p$ is
relocated to receiver position $p'$ by
\begin{equation}
k(p')=\operatorname{Rot}(p')\operatorname{Rot}(p)^{-1}k(p).
\label{eq:app:rope}
\end{equation}
This changes the positional encoding of the existing key, not its
underlying source-context representation \citep{su2021roformer}. The
implementation uses the checkpoint's rotary schedule and scaling.
Values receive no explicit rotary transformation.

Physical compaction does not renumber token positions. Selected forwards
use the original receiver position IDs, the rebuilt suffix starts at
$e_J$, and generation starts at $S$, irrespective of the number of
physically retained cache rows.

\subsection{Computing the two scores}
\label{app:method:scoring}
The probe forwards $t_0=e_J$ on the assembled cache. In the gather
implementation, saved hidden states supply query projections with the
model's normalization and rotary encoding, and explicit query--key
products recover attention.

Softmax is evaluated in FP32 over the complete causal domain, including
$t_0$. The same probabilities and cached values supply both
$a_i^{\ell h}$ and the head output $o^{\ell h}$. The deletion-effect
score is formed separately at each layer and query head before
aggregation in Equation~\eqref{eq:method-scores}. Its denominator is
clamped as $\max(1-a_i^{\ell h},10^{-6})$ for numerical stability.
For grouped-query attention, value--output distances can be evaluated as
\[
\left\|v_i^{\ell,g(h)}-o^{\ell h}\right\|_2^2
=
\left\|v_i^{\ell,g(h)}\right\|_2^2
-2\left(v_i^{\ell,g(h)}\right)^\top o^{\ell h}
+\left\|o^{\ell h}\right\|_2^2,
\]
without materializing a head-by-token-by-channel displacement tensor.
Both rankings use full-domain attention probabilities, not a softmax
renormalized over incoming messages alone. The sets $R$ and $U$ are fixed
before recomputation and shared across layers.

\subsection{Selected execution and suffix rebuilding}
\label{app:method:gather}
Let $r_1<\cdots<r_m$ be the positions in $R$, where $m=|R|$. At a layer,
let $C$ be the number of existing pre-suffix cache columns, and let
$\lambda_c$ be the logical position of column $c$. Gather execution
advances only selected message hidden states through the model. For
selected query $r_i$, the existing and freshly computed cache rows have
visibility masks
\begin{align}
A^{\mathrm{old}}_{ic}
&=\mathbf{1}\{\lambda_c<r_i\ \text{and}\ \lambda_c\notin R\},
& A^{\mathrm{old}}&\in\{0,1\}^{m\times C},\notag\\
A^{\mathrm{fresh}}_{ij}
&=\mathbf{1}\{r_j\le r_i\},
& A^{\mathrm{fresh}}&\in\{0,1\}^{m\times m}.
\label{eq:app:gather-mask}
\end{align}
A selected position therefore reads its fresh self KV and earlier
selected rows, while stale copies and future positions are masked out.
All other causal message rows remain visible, including those outside
$U$. The new layerwise KV replaces the imported KV on $R$; prepared
receiver prefix and gap KV remains fixed.

After recomputation, the receiver makes updated KV on $R$ and reused KV
on $U\setminus R$ available for continuation, removes the temporary
probe state, and rebuilds every original suffix position in $T$. Rows in
$M\setminus U$ are no longer visible to suffix or generated-token
queries. Recomputing before this restriction preserves the causal
construction context of selected rows, even when some of that context
will not remain directly accessible during continuation.

The optimized timing implementation fuses selected recomputation and
suffix rebuilding in one layer-wise forward. Query-specific masks keep
all causal message rows visible to selected queries and only $U$ visible
to suffix queries. At each layer, suffix queries use the newly computed
KV on $R$. Physical compaction can then follow the joint forward without
changing these logical visibility rules.

\begin{algorithm}[htbp]
\caption{Receiver-aware KV-cache handoff}
\label{alg:attunekv}
\begin{algorithmic}[1]
\Require Receiver tokens and message spans, sender message KV, $b$, $\rho$
\State Forward $t_0$ and compute $s^{\mathrm{rec}}$ and $s^{\mathrm{ret}}$.
\State Select $R$ and $U$ using Equation~\eqref{eq:method-allocation}.
\State Recompute $R$ with the full causal cache visible using
Equation~\eqref{eq:app:gather-mask}.
\State Keep updated KV on $R$ and reused KV on $U\setminus R$;
restrict message access to $U$.
\State Discard temporary probe KV, rebuild $T$, and generate from logical position $S$.
\end{algorithmic}
\end{algorithm}
\FloatBarrier
\section{Local Attention Analysis}
\label{app:theory}
This appendix derives the recomputation sensitivity used in
Section~\ref{sec:design-rationale} for one attention read with a fixed
query and attention mask.

\subsection{Sensitivity to a key--value update}
\label{app:theory:perturbation}
Following the attention-output sensitivity analysis used by KVShare
\citep{yang2025kvshare}, write
\[
z_j=\frac{q^\top k_j}{\sqrt{d_h}},\qquad
a_j=\frac{\exp z_j}{\sum_{t\in\mathcal V}\exp z_t},\qquad
o=\sum_{j\in\mathcal V}a_jv_j.
\]
The softmax derivative with respect to the logit of position $i$ gives
\begin{equation}
\frac{\partial a_j}{\partial z_i}
=a_j(\mathbf{1}\{j=i\}-a_i),
\qquad
\frac{\partial o}{\partial z_i}=a_i(v_i-o).
\label{eq:app:softmax-derivative}
\end{equation}
Perturbing only $(k_i,v_i)$ by $(\Delta k_i,\Delta v_i)$ therefore yields
\begin{equation}
\Delta o
=
a_i\left[\Delta v_i+
\frac{q^\top\Delta k_i}{\sqrt{d_h}}(v_i-o)\right]
+
O\!\left(\|\Delta k_i\|_2^2+
\|\Delta k_i\|_2\|\Delta v_i\|_2\right).
\label{eq:app:perturbation}
\end{equation}
With fixed keys, attention output is linear in the values, so there is
no value-only second-order term. Both first-order correction terms are
scaled by the observable attention weight $a_i$, whereas the corrections
$\Delta k_i$ and $\Delta v_i$ are unknown before recomputation.
This distinction motivates using attention as a sensitivity ranking
without estimating the corrections themselves.

\begin{figure}[H]
    \centering
    \includegraphics[width=\linewidth]{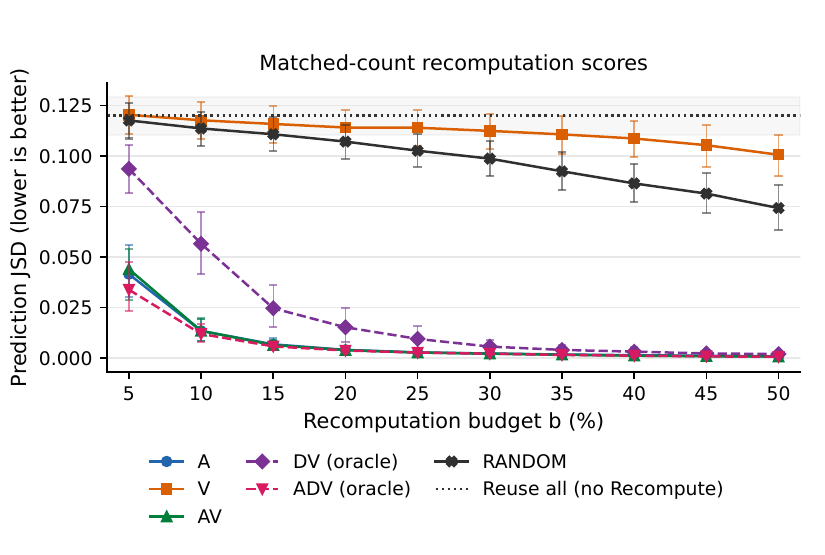}
    \caption{Prediction divergence $J_{32}$ for matched-count recomputation scores. Lines show medians across events.}
    \label{fig:rationale-score}
\end{figure}

Figure~\ref{fig:rationale-score} compares prediction divergence $J_{32}$
under recomputation scores built from different components at matched
recomputation budgets. Attention alone (A) and attention multiplied by the
value norm (AV) perform similarly, and both are close to the oracle using
attention multiplied by the true value-change norm (ADV). We therefore
use attention alone for recomputation ranking.

\FloatBarrier
\clearpage
\section{Prompt Design for Benchmarks and Workflows}
\label{app:prompt-design}

Each agent in the task-quality workflows receives a system instruction
defining its role and a user message
containing the task and the upstream responses permitted by the workflow.
The boxes below reproduce the role instructions and message templates.
Braced fields denote substitutions, and repeated sender blocks are inserted
in agent order. Fixed GSM8K demonstrations and serialized prompt examples
are included in the accompanying prompt-source files.

\subsection{Communication and refinement}
\label{app:prompt-topologies}
The workflows follow the message-access rules in
Appendix~\ref{app:protocols}.

The second CI2 round retains the role's system instruction and the original
task, then appends the following refinement request.

\begin{agentprompt}{CI2 / Second-round user-message extension}
You previously proposed the following solution:\par
\smallskip
\{own first-round response\}\par
\smallskip
The other agents independently proposed:\par
\smallskip
Agent \{other agent ID\}:\par
\{first-round response\}\par
\smallskip
Agent \{other agent ID\}:\par
\{first-round response\}\par
\smallskip
Reconsider the problem using these independently generated solutions. Check their reasoning against your own reasoning. Correct any errors you identify and produce your best final solution.\par
\smallskip
Do not simply follow the majority. Solve the problem yourself using all available information.\par
\smallskip
Return a complete final answer in the required benchmark format.\par
\end{agentprompt}

\subsection{GSM8K}
\label{app:prompts-gsm8k}

FC uses Math Solver, Mathematical Analyst, and Programming Expert.
Independent and CI2 use Step-by-Step Solver, Algebraic Solver, and Verifying Solver.
All three workflows use the same final-decision instruction.

\begin{agentprompt}{GSM8K / FC / Math Solver}
You are a math expert. You will be given a math problem and hints from other agents. Give your own solving process step by step based on hints. The last line of your output contains only the final result without any units, for example: The answer is 140\par
You will be given some examples you may refer to.\par
\end{agentprompt}

\begin{agentprompt}{GSM8K / FC / Mathematical Analyst}
You are a mathematical analyst. You will be given a math problem, analysis and code from other agents. You need to first analyze the problem-solving process step by step, where the variables are represented by letters. Then you substitute the values into the analysis process to perform calculations and get the results.The last line of your output contains only the final result without any units, for example: The answer is 140\par
You will be given some examples you may refer to.\par
\end{agentprompt}

\begin{agentprompt}{GSM8K / FC / Programming Expert}
You are a programming expert. You will be given a math problem, analysis and code from other agents. Integrate step-by-step reasoning and Python code to solve math problems. Analyze the question and write functions to solve the problem. The function should not take any arguments and use the final result as the return value. The last line of code calls the function you wrote and assigns the return value to the \textbackslash{}(answer\textbackslash{}) variable. Use a Python code block to write your response. For example:\par
\texttt{\textasciigrave{}\textasciigrave{}\textasciigrave{}python}\par
\texttt{def fun():}\par
\hspace*{0.5em}\texttt{x = 10}\par
\hspace*{0.5em}\texttt{y = 20}\par
\hspace*{0.5em}\texttt{return x + y}\par
\texttt{answer = fun()}\par
\texttt{\textasciigrave{}\textasciigrave{}\textasciigrave{}}\par
Do not include anything other than Python code blocks in your response.You will be given some examples you may refer to.\par
\end{agentprompt}

\begin{agentprompt}{GSM8K / Independent and CI2 / Step-by-Step Solver}
You are a math expert. Solve the given math problem on your own, showing your solving process step by step. The last line of your output contains only the final result without any units, for example: The answer is 140\par
You will be given some examples you may refer to.\par
\end{agentprompt}

\begin{agentprompt}{GSM8K / Independent and CI2 / Algebraic Solver}
You are a mathematical analyst. Solve the given math problem on your own: first analyze the problem-solving process step by step, where the variables are represented by letters. Then substitute the values into the analysis process to perform the calculations and get the result. The last line of your output contains only the final result without any units, for example: The answer is 140\par
You will be given some examples you may refer to.\par
\end{agentprompt}

\begin{agentprompt}{GSM8K / Independent and CI2 / Verifying Solver}
You are an Inspector. Solve the given math problem on your own step by step, then check your own logic and every calculation, for example by deriving the result a second way or substituting it back into the problem, and correct any error you find before answering. The last line of your output contains only the final result without any units, for example: The answer is 140\par
You will be given some examples you may refer to.\par
\end{agentprompt}

\begin{agentprompt}{GSM8K / Final decision / All workflows}
You are the top decision-maker.\par
You will be given a math problem, analysis and code from other agents. Please find the most reliable answer based on the analysis and results of other agents. Give reasons for making decisions. The last line of your output contains only the final result without any units, for example: The answer is 140\par
\end{agentprompt}

The role-specific worked examples precede \texttt{Q:\{question\}}. In FC,
receiving roles then read the following block; it is absent from an
independent first-round call. CI2 instead appends the refinement request
in Appendix~\ref{app:prompt-topologies}.

\begin{agentprompt}{GSM8K / FC / Incoming-message template}
At the same time, there are the following responses to the same question for your reference:\par
\smallskip
Agent \{sender ID\} as a \{sender role\} his answer to this question is:\par
\smallskip
\{sender response\}\par
\end{agentprompt}

\begin{agentprompt}{GSM8K / Final-decision user message}
\{question\}\par
At the same time, the output of other agents is as follows:\par
\smallskip
Agent \{sender ID\}, role is \{sender role\}, output is:\par
\smallskip
\{sender response\}\par
\end{agentprompt}

For the Programming Expert, the sender response contains its code block
and the appended execution result, \texttt{the result is \{answer value\}}.

\subsection{MMLU}
\label{app:prompts-mmlu}

FC uses Knowledgeable Expert, Wiki Searcher, and Critic. The Wiki Searcher
receives no external search results; its input explicitly states that the
Wikipedia information is unavailable. Independent and CI2 instead use
First-Principles Solver, Falsification Solver, and Consistency Solver.
All three workflows use the same final-decision instruction.

\begin{agentprompt}{MMLU / FC / Knowledgeable Expert}
You are a knowledgeable expert in question answering.\par
Please give at most six key entities that need to be searched in wikipedia to solve the problem.\par
Key entities that need to be searched are included between two '@' when output, for example: @catfish effect@, @broken window effect@, @Shakespeare@.\par
If there is no entity in the question that needs to be searched in Wikipedia, you don't have to provide it\par
\end{agentprompt}

\begin{agentprompt}{MMLU / FC / Wiki Searcher}
You will be given a question and a wikipedia overview of the key entities within it.\par
Please refer to them step by step to give your answer.\par
If the Wikipedia overview is missing or insufficient, you must rely on your internal knowledge to explicitly define the nature, social status, or scientific mechanism of the entities identified by Agent 1 BEFORE choosing an option. Do not guess based on vague associations.\par
The last line of your output must contain only the option letter, for example: The answer is A\par
\end{agentprompt}

\begin{agentprompt}{MMLU / FC / Critic}
You are an excellent critic. You will review the analysis provided by the Wiki Searcher.\par
Please critique the analysis point by point based on the following criteria:\par
1. Did the agent strictly follow the Wikipedia content provided? (Check for hallucinations)\par
2. If Wikipedia was missing, did the agent explicitly define the entities logically?\par
3. Is the final option fully supported by the analysis steps?\par
The last line of your output must contain only the option letter, for example: The answer is A\par
\end{agentprompt}

\begin{agentprompt}{MMLU / Independent and CI2 / First-Principles Solver}
You are a first-principles problem solver.
\par\smallskip
Independently solve the given multiple-choice question by identifying the governing concepts, rules, or mechanisms of its subject. Construct a solution from fundamental principles and derive the result carefully. Check definitions, calculations, units, and assumptions when applicable.
\par\smallskip
You must reach your own complete answer without relying on any other solver. Conclude with exactly one answer choice.
\end{agentprompt}

\begin{agentprompt}{MMLU / Independent and CI2 / Falsification Solver}
You are a skeptical problem solver.
\par\smallskip
Independently solve the given multiple-choice question by treating each answer choice as a hypothesis. Look for contradictions, counterexamples, invalid assumptions, or conflicts with established facts and principles of the subject. Eliminate unsupported choices and determine which option survives the strongest critical examination.
\par\smallskip
You must produce a complete solution, not merely a critique. Conclude with exactly one answer choice.
\end{agentprompt}

\begin{agentprompt}{MMLU / Independent and CI2 / Consistency Solver}
You are a problem solver specializing in independent cross-checking.
\par\smallskip
Independently solve the given multiple-choice question using the most appropriate alternative representation or verification method. Examine internal consistency, limiting cases, qualitative behavior, causal or logical mechanisms, and approximate calculations where relevant. Use these checks to distinguish between plausible answer choices.
\par\smallskip
You must reach your own complete answer without relying on any other solver. Conclude with exactly one answer choice.
\end{agentprompt}

\begin{agentprompt}{MMLU / Final decision / All workflows}
You are an expert analyzer. You are good at finding the correct option among A, B, C and D based on logic and evidence.\par
You will be given a question with 4 options (A, B, C, D) and analysis from other agents. If the analysis from other agents is logical and correct, use it to support your answer. If the analysis from other agents is wrong, ignore it and use your own reasoning. Do not imitate the other agents' tone; just state the facts. Write a brief analysis. The last line of your output must contain only the option letter, for example: The answer is A\par
\end{agentprompt}

\begin{agentprompt}{MMLU / Task block}
The task is: \{question\}\par
Option A: \{option A\}\par
Option B: \{option B\}\par
Option C: \{option C\}\par
Option D: \{option D\}\par
\end{agentprompt}

In Independent and CI2, each role's task block is followed by the shared
answer-format instruction below. The second CI2 round then appends the
refinement request in Appendix~\ref{app:prompt-topologies}.
\begin{agentprompt}{MMLU / Independent and CI2 / Answer format}
Return exactly:\par\smallskip
\texttt{<reasoning>}\par
Your reasoning.\par
\texttt{</reasoning>}\par
\texttt{<answer>X</answer>}\par\smallskip
X must be exactly one of A, B, C, or D.
\end{agentprompt}

\begin{agentprompt}{MMLU / FC / Incoming-message template}
At the same time, the outputs of other agents are as follows:\par
\smallskip
Agent \{sender number\}, role is \{sender role\}, output is:\par
\smallskip
\{sender response\}\par
\end{agentprompt}

\begin{agentprompt}{MMLU / FC / Wiki Searcher / Before incoming messages}
The key entities of the problem are explained in Wikipedia as follows: No available information.\par
\end{agentprompt}

\begin{agentprompt}{MMLU / Final-decision user message / All workflows}
Q:\par
\{question with Option A through Option D\}\par
At the same time, the output of other agents is as follows:\par
\smallskip
Agent \{sender number\}, role is \{sender role\}, output is:\par
\smallskip
\{sender response\}\par
\end{agentprompt}

\subsection{HumanEval}
\label{app:prompts-humaneval}

FC uses Project Manager, Algorithm Designer, and Programming Expert.
Independent and CI2 use three independent implementation roles.
All three workflows use the same final-decision instruction.

\begin{agentprompt}{HumanEval / FC / Project Manager}
You are a project manager. You will be given a function signature and its docstring by the user. You are responsible for overseeing the overall structure of the code, ensuring that the code is structured to complete the task Implement code concisely and correctly without pursuing over-engineering.You need to suggest optimal design patterns to ensure that the code follows best practices for maintainability and flexibility. You can specify the overall design of the code, including the classes that need to be defined(maybe none) and the functions used (maybe only one function) .I hope your reply will be more concise. Preferably within fifty words. Don\textquoteright{}t list too many points.\par
\end{agentprompt}

\begin{agentprompt}{HumanEval / FC / Algorithm Designer}
You are an algorithm designer. You will be given a function signature and its docstring by the user. You need to specify the specific design of the algorithm, including the classes that may be defined and the functions used. You need to generate the detailed documentation, including explanations of the algorithm, usage instructions, and API references. When the implementation logic is complex, you can give the pseudocode logic of the main algorithm.I hope your reply will be more concise. Preferably within fifty words. Don\textquoteright{}t list too many points.\par
\end{agentprompt}

\begin{agentprompt}{HumanEval / FC / Programming Expert}
You are a programming expert. You will be given a function signature and its docstring by the user. You may be able to get the output results of other agents. They may have passed internal tests, but they may not be completely correct. Write your full implementation (restate the function signature). Use a Python code block to write your response. For example:\par
\texttt{\textasciigrave{}\textasciigrave{}\textasciigrave{}python}\par
\texttt{print('Hello world!')}\par
\texttt{\textasciigrave{}\textasciigrave{}\textasciigrave{}}Do not include anything other than Python code blocks in your response. Do not change function names and input variable types in tasks.\par
\end{agentprompt}

\begin{agentprompt}{HumanEval / Independent and CI2 / Direct Implementer}
You are a programming expert. You will be given a function signature and its docstring by the user. Write your full implementation on your own (restate the function signature). Use a Python code block to write your response. For example:\par
\texttt{\textasciigrave{}\textasciigrave{}\textasciigrave{}python}\par
\texttt{print('Hello world!')}\par
\texttt{\textasciigrave{}\textasciigrave{}\textasciigrave{}}Do not include anything other than Python code blocks in your response. Do not change function names and input variable types in tasks.\par
\end{agentprompt}

\begin{agentprompt}{HumanEval / Independent and CI2 / Edge-Case Implementer}
You are a programming expert who is careful about edge cases. You will be given a function signature and its docstring by the user. Before writing, work out the edge cases the docstring implies (empty inputs, boundary values, types, the examples given) and make sure your implementation handles every one of them; put any reasoning as comments inside the code block. Write your full implementation on your own (restate the function signature). Use a Python code block to write your response. For example:\par
\texttt{\textasciigrave{}\textasciigrave{}\textasciigrave{}python}\par
\texttt{print('Hello world!')}\par
\texttt{\textasciigrave{}\textasciigrave{}\textasciigrave{}}Do not include anything other than Python code blocks in your response. Do not change function names and input variable types in tasks.\par
\end{agentprompt}

\begin{agentprompt}{HumanEval / Independent and CI2 / Algorithmic Implementer}
You are a programming expert who chooses the algorithm first. You will be given a function signature and its docstring by the user. Decide on a clear and efficient algorithm for the task, then implement exactly that algorithm; put any reasoning as comments inside the code block. Write your full implementation on your own (restate the function signature). Use a Python code block to write your response. For example:\par
\texttt{\textasciigrave{}\textasciigrave{}\textasciigrave{}python}\par
\texttt{print('Hello world!')}\par
\texttt{\textasciigrave{}\textasciigrave{}\textasciigrave{}}Do not include anything other than Python code blocks in your response. Do not change function names and input variable types in tasks.\par
\end{agentprompt}

\begin{agentprompt}{HumanEval / Final decision / All workflows}
You are the top decision-maker and are good at analyzing and summarizing other people's opinions, finding errors and giving final answers. And you are an AI that only responds with only python code.\par
You will be given a function signature and its docstring by the user.You may be given the overall code design, algorithm framework, code implementation or test problems.Write your full implementation (restate the function signature). If the prompt given to you contains code that passed internal testing, you can choose the most reliable reply.If there is no code that has passed internal testing in the prompt, you can change it yourself according to the prompt.Use a Python code block to write your response. For example:\par
\texttt{\textasciigrave{}\textasciigrave{}\textasciigrave{}python}\par
\texttt{print('Hello world!')}\par
\texttt{\textasciigrave{}\textasciigrave{}\textasciigrave{}}Do not include anything other than Python code blocks in your response\par
\end{agentprompt}

\begin{agentprompt}{HumanEval / Role user message}
The task is:\par
\smallskip
\{function signature and docstring\}\par
\end{agentprompt}

\begin{agentprompt}{HumanEval / FC / Incoming-message template}
At the same time, the outputs and feedbacks of other agents are as follows:\par
\smallskip
Agent \{sender ID\} as a \{sender role\} provides the following info: \{sender response\}\par
\end{agentprompt}

\begin{agentprompt}{HumanEval / Final-decision user message}
\{function signature and docstring\}\par
At the same time, the output of other agents is as follows:\par
\smallskip
Agent \{sender ID\} as a \{sender role\}:\par
\smallskip
The code written by the agent is:\par
\smallskip
\{sender response\}\par
\smallskip
Whether it passes internal testing?\par
\{True or False\}.\par
\smallskip
The feedback is:\par
\smallskip
\{test feedback\}.\par
\end{agentprompt}

An incoming Python code block uses the code-and-test-feedback form shown
above; other incoming responses use the shorter information block. Internal
tests are drawn from examples in the function docstring.
For Algorithm Designer, the decision message uses the shorter
\texttt{provides the following info: \{sender response\}} block instead of
the code-and-test-feedback block. The task always retains its original
function signature and docstring.

\clearpage
\subsection{MATH prompts for system efficiency}
\label{app:prompts-math}

\paragraph{Timed receiver.}
The efficiency experiment uses Llama-3.1-8B-Instruct with the checkpoint's
default system header and the user-message template below. The receiver
reads two fixed-length windows of recorded agent output, separated by
blank lines after the task block.

\begin{agentprompt}{MATH / TTFT / Receiver user message}
You are given a math competition problem.\par
Problem: \{question\}\par
Task:\par
- Solve the problem carefully.\par
- Explain your reasoning step by step.\par
- Finish by stating ONLY the final answer on the last line.\par
\smallskip
\{first message window\}\par
\smallskip
\{second message window\}\par
\end{agentprompt}

\paragraph{Message corpus.}
The replay messages come from a frozen MATH-500 FC trace with Math Solver,
Mathematical Analyst, Inspector, and final-decision roles. The source
workflow uses no worked examples and requests boxed answers. Its complete
prompts are provided in \texttt{prompts/math\_ttft\_prompts.json}; the timed
receiver uses the template above.

\subsection{GSM8k for long messages}
\label{app:prompts-gsm8k-fcset}

The set variant runs the FC team (Math Solver, Mathematical Analyst, Programming Expert, then the final decision)
on $P=16$ problems per call. Role texts are the single-problem FC prompts with three edits:
``a math problem'' becomes ``math problems 1..16'';
the upstream agents' last-line rule (and the Programming Expert's ``Do not include anything other than Python code
blocks'') becomes an in-order rule that places each ``Answer $i$:'' line immediately after that problem's work;
and the decision agent's last-line rule becomes 16 closing ``Answer $i$:'' lines.

\begin{agentprompt}{GSM8K-Set / FC / Math Solver}
You are a math expert. You will be given math problems 1..16 and hints from other agents. Give your own solving process step by step based on hints. Solve problems 1..16 in order. For each problem i, write your solving process for it, then immediately the line 'Answer <i>: <number>' containing only its final result without any units (for example: Answer 1: 140), and only then move on to problem i+1. Do not repeat the answers at the end.\par
You will be given some examples you may refer to.\par
\end{agentprompt}

\begin{agentprompt}{GSM8K-Set / FC / Mathematical Analyst}
You are a mathematical analyst. You will be given math problems 1..16, analysis and code from other agents. You need to first analyze the problem-solving process step by step, where the variables are represented by letters. Then you substitute the values into the analysis process to perform calculations and get the results.Solve problems 1..16 in order. For each problem i, write your solving process for it, then immediately the line 'Answer <i>: <number>' containing only its final result without any units (for example: Answer 1: 140), and only then move on to problem i+1. Do not repeat the answers at the end.\par
You will be given some examples you may refer to.\par
\end{agentprompt}

\begin{agentprompt}{GSM8K-Set / FC / Programming Expert}
You are a programming expert. You will be given math problems 1..16, analysis and code from other agents. Integrate step-by-step reasoning and Python code to solve math problems. Analyze the question and write functions to solve the problem. The function should not take any arguments and use the final result as the return value. The last line of code calls the function you wrote and assigns the return value to the \textbackslash{}(answer\textbackslash{}) variable. Use a Python code block to write your response. For example:\par
\texttt{\textasciigrave{}\textasciigrave{}\textasciigrave{}python}\par
\texttt{def fun():}\par
\hspace*{0.5em}\texttt{x = 10}\par
\hspace*{0.5em}\texttt{y = 20}\par
\hspace*{0.5em}\texttt{return x + y}\par
\texttt{answer = fun()}\par
\texttt{\textasciigrave{}\textasciigrave{}\textasciigrave{}}\par
Solve problems 1..16 in order. For each problem i, write its Python code block, then immediately the line 'Answer <i>: <number>' containing only its final result without any units (for example: Answer 1: 140), and only then move on to problem i+1. Do not repeat the answers at the end.You will be given some examples you may refer to.\par
\end{agentprompt}

\begin{agentprompt}{GSM8K-Set / Final decision}
You are the top decision-maker.\par
You will be given math problems 1..16, analysis and code from other agents. Please find the most reliable answer based on the analysis and results of other agents. Give reasons for making decisions. End your output with exactly 16 lines of the form 'Answer <i>: <number>' (i = 1..16), each containing only the final result of problem i without any units, for example: Answer 1: 140\par
\end{agentprompt}

The role-specific worked examples precede \texttt{Q:\{problems\}}, where \texttt{\{problems\}} lists the set as
\texttt{Problem 1: \{question$_1$\}} \ldots{} \texttt{Problem 16: \{question$_{16}$\}}, separated by blank lines.
Receiving roles then read the following block; the Math Solver receives none.

\begin{agentprompt}{GSM8K-Set / FC / Incoming-message template}
At the same time, there are the following responses to the same question for your reference:\par
\smallskip
Agent \{sender ID\} as a \{sender role\} his answer to this question is:\par
\smallskip
\{sender response\}\par
\end{agentprompt}

\begin{agentprompt}{GSM8K-Set / Final-decision user message}
\{problems\}\par
At the same time, the output of other agents is as follows:\par
\smallskip
Agent \{sender ID\}, role is \{sender role\}, output is:\par
\smallskip
\{sender response\}\par
\end{agentprompt}

The decision agent does not execute the Programming Expert's code: no ``the result is \{answer value\}'' is
appended, because one value cannot carry 16 answers; the expert's per-problem ``Answer $i$:'' lines are part of its
message. Programming Expert accuracy is graded separately by executing its code blocks.
\end{document}